\pdfoutput=1
\documentclass{article}

\usepackage{arxiv}

\usepackage[utf8]{inputenc}
\usepackage[T1]{fontenc}
\usepackage{microtype}
\usepackage{graphicx}
\usepackage{booktabs}
\usepackage[colorlinks=true,linkcolor=fcblue,citecolor=fcblue,urlcolor=fcblue]{hyperref}
\usepackage{amsmath}
\usepackage{amssymb}
\usepackage{amsthm}
\usepackage{mathtools}
\usepackage{xcolor}
\usepackage{multirow}
\usepackage{float}
\usepackage{array}
\usepackage{listings}
\usepackage[round]{natbib}
\usepackage{algorithm}
\usepackage{algorithmic}
\usepackage{tikz}
\usetikzlibrary{arrows.meta,positioning,calc}

\definecolor{fcblue}{HTML}{2166AC}
\definecolor{fcred}{HTML}{B2182B}
\definecolor{fcink}{HTML}{1A1A1A}
\definecolor{fcmuted}{HTML}{595959}
\definecolor{codebg}{HTML}{FAFAFA}
\definecolor{codecmt}{HTML}{4A6B5D}
\definecolor{codestr}{HTML}{8C3B2B}
\lstdefinestyle{ccfpython}{
  language=Python,
  backgroundcolor=\color{codebg},
  basicstyle=\ttfamily\footnotesize\color{fcink},
  keywordstyle=\bfseries\color{fcblue},
  commentstyle=\itshape\color{codecmt},
  stringstyle=\color{codestr},
  numbers=left,
  numberstyle=\tiny\color{fcmuted},
  numbersep=8pt,
  frame=leftline,
  framerule=2pt,
  rulecolor=\color{fcblue},
  framesep=6pt,
  xleftmargin=14pt,
  aboveskip=8pt,
  belowskip=8pt,
  breaklines=true,
  showstringspaces=false,
  tabsize=4
}
\definecolor{tfgray}{HTML}{F4F4F4}
\definecolor{tfattn}{HTML}{FCE2B6}
\definecolor{tfnorm}{HTML}{F4F6C6}
\definecolor{tfffn}{HTML}{C6E2F5}
\definecolor{fcbasebd}{HTML}{636363}

\newtheorem{proposition}{Proposition}
\newtheorem{corollary}{Corollary}
\newtheorem{remark}{Remark}

\title{From Weight-Space Surgery to Contrastive Filtering:\\
Post-Hoc Repair of LoRA Fine-Tuning Drift}

\renewcommand{\shorttitle}{From Weight-Space Surgery to Contrastive Filtering}

\author{
  Soheyl Massoudi$^{1,}$\thanks{Corresponding author: \texttt{smassoudi@ethz.ch}} \quad
  Nathan Corecco$^{1}$ \quad
  Gregory Duth\'e$^{2}$ \quad
  Mark Fuge$^{1}$ \\[6pt]
  $^{1}$Department of Mechanical and Process Engineering, ETH Zurich, Switzerland \\
  $^{2}$Department of Civil, Environmental and Geomatic Engineering, ETH Zurich, Switzerland
}

\begin{document}
\maketitle

\begin{abstract}
LoRA fine-tuning rapidly adapts open-weight language models to new domains, but often harms general reasoning, instruction following, and safety alignment.
Recent \emph{weight-space programming} agents perform gradient-free weight updates based on internal activations to correct small synthetic bugs, yet it remained unclear whether they scale to multi-billion-parameter LLMs or yield a reusable algorithm.
We evaluate autonomous weight-editing agents on 4B--27B LLMs for programmatic CAD generation under a held-out evaluation protocol.
Gradient-free weight editing fails to bootstrap new CAD skills from scratch, but effectively corrects catastrophic fine-tuning drift on 4B, 8B, and 27B models, reducing general-text KL drift by up to $94\%$ while maintaining task accuracy.
Auditing these runs shows that independent agent runs converge on the same closed-form operator on the LoRA input factor, which we formalize as \emph{Contrastive Covariance Filtering (CCF)}.
Using domain and general activation covariances from a single forward pass, CCF computes a closed-form filter that retains domain behavior while suppressing general drift in minutes on one GPU without retraining.
We evaluate CCF across three domains and three seeds each: programmatic CAD on 4B--27B models, MetaMathQA math on Llama-3.2-1B, and Dolly-15k safety on Qwen3.5-4B.
Compared to WiSE-FT, CCF achieves up to $17.9\times$ lower KL at higher CAD accuracy and $93\%$ less WikiText-2 forgetting on math.
On safety, it restores HEx-PHI alignment from $46.7\%$ to $95.3\%$, and across benchmarks it outperforms Safe LoRA and training-time subspace baselines.
\end{abstract}


\section{Introduction}
\label{sec:intro}

Low-Rank Adaptation (LoRA)~\citep{hu2022lora} is the de facto method for adapting open-weight large language models (LLMs) to technical domains, structured outputs, and custom workflows.
Despite the small number of parameters being updated, even a single epoch of LoRA supervised fine-tuning (SFT) often leads to catastrophic forgetting~\citep{biderman2024lora}: general-text distributions shift markedly, chain-of-thought reasoning breaks down, and safety alignment degrades even on benign fine-tuning data~\citep{qi2024finetuning}.

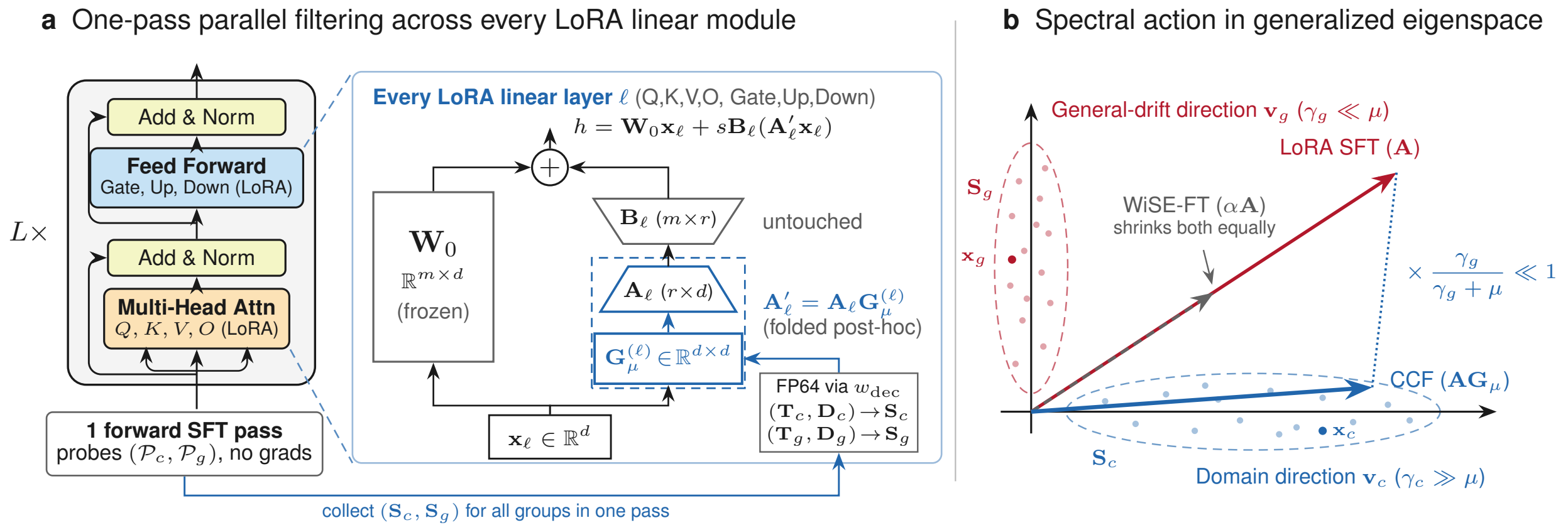
\begin{figure}[t]
  \centering
  \resizebox{\textwidth}{!}{%
  \sffamily
  \begin{tikzpicture}[
    >=Stealth,
    font=\footnotesize\sffamily,
    every node/.style={text=fcink, font=\sffamily}
  ]
  \begin{scope}[shift={(0,0)}]
    \node[font=\small\sffamily, anchor=base west] at (-0.15, 5.05) {{\bfseries a}\hspace{5pt}One-pass parallel filtering across every LoRA linear module};

    \draw[draw=fcink, fill=tfgray, rounded corners=6pt, line width=0.7pt]
      (0.28, 0.96) rectangle (3.12, 4.46);
    \node[anchor=east, font=\footnotesize, color=fcink] at (0.20, 2.71) {$L\times$};

    \node[draw=fcink, fill=tfattn, rounded corners=2.5pt, line width=0.65pt,
          minimum width=2.04cm, minimum height=0.68cm, align=center, font=\scriptsize]
      (mha) at (1.76, 1.72) {\textbf{Multi-Head Attn}\\[-1.5pt]{\tiny $Q, K, V, O$ (LoRA)}};
    \node[draw=fcink, fill=tfnorm, rounded corners=2pt, line width=0.65pt,
          minimum width=2.04cm, minimum height=0.34cm, font=\scriptsize]
      (an1) at (1.76, 2.42) {Add \& Norm};

    \node[draw=fcink, fill=tfffn, rounded corners=2.5pt, line width=0.65pt,
          minimum width=2.04cm, minimum height=0.66cm, align=center, font=\scriptsize]
      (ffn) at (1.76, 3.34) {\textbf{Feed Forward}\\[-1.5pt]{\tiny Gate, Up, Down (LoRA)}};
    \node[draw=fcink, fill=tfnorm, rounded corners=2pt, line width=0.65pt,
          minimum width=2.04cm, minimum height=0.34cm, font=\scriptsize]
      (an2) at (1.76, 4.04) {Add \& Norm};

    \draw[->, draw=fcink, line width=0.6pt] (1.76, 0.68) -- (mha.south);
    \draw[->, draw=fcink, line width=0.55pt, rounded corners=3pt]
      (1.76, 1.12) -- (1.18, 1.12) -- (1.18, 1.40);
    \draw[->, draw=fcink, line width=0.55pt, rounded corners=3pt]
      (1.76, 1.12) -- (2.34, 1.12) -- (2.34, 1.40);
    \draw[->, draw=fcink, line width=0.6pt] (mha.north) -- (an1.south);
    \draw[->, draw=fcink, line width=0.6pt] (an1.north) -- (ffn.south);
    \draw[->, draw=fcink, line width=0.6pt] (ffn.north) -- (an2.south);
    \draw[->, draw=fcink, line width=0.6pt] (an2.north) -- (1.76, 4.66);

    \draw[->, draw=fcink, line width=0.6pt, rounded corners=4pt]
      (1.76, 1.08) -- (0.52, 1.08) -- (0.52, 2.42) -- (an1.west);
    \draw[->, draw=fcink, line width=0.6pt, rounded corners=4pt]
      (1.76, 2.82) -- (0.52, 2.82) -- (0.52, 4.04) -- (an2.west);

    \node[draw=fcbasebd, fill=white, rounded corners=2pt, line width=0.55pt, align=center, font=\scriptsize, minimum width=2.60cm]
      (sftpass) at (1.62, 0.28) {\textbf{1 forward SFT pass}\\[-1pt]{\scriptsize probes $(\mathcal{P}_c, \mathcal{P}_g)$, no grads}};

    \draw[draw=fcblue!75, densely dashed, line width=0.55pt] (ffn.north east) -- (3.55, 4.56);
    \draw[draw=fcblue!75, densely dashed, line width=0.55pt] (mha.south east) -- (3.55, 0.06);

    \draw[draw=fcblue!45, rounded corners=3pt, line width=0.55pt] (3.55, 0.06) rectangle (10.32, 4.56);
    \node[anchor=north west, font=\scriptsize, color=fcblue] at (3.66, 4.49) {\textbf{Every LoRA linear layer $\ell$} {\color{fcmuted}(Q,K,V,O, Gate,Up,Down)}};

    \begin{scope}[shift={(3.72, 0.08)}]
      \node[draw=fcink, fill=white, minimum width=1.40cm, minimum height=0.34cm, line width=0.6pt, font=\scriptsize]
        (x) at (2.10, 0.28) {$\mathbf{x}_\ell \in \mathbb{R}^d$};

      \node[draw=fcbasebd, fill=white, minimum width=1.38cm, minimum height=1.95cm, line width=0.65pt, align=center]
        (W0) at (0.76, 2.12) {$\mathbf{W}_0$\\[1pt]{\scriptsize $\mathbb{R}^{m \times d}$}\\[-1pt]{\scriptsize\color{fcmuted}(frozen)}};

      \node[draw=fcblue, fill=white, minimum width=1.42cm, minimum height=0.52cm, line width=0.8pt, align=center, font=\scriptsize]
        (G) at (3.46, 1.18) {\color{fcblue}$\mathbf{G}_\mu^{(\ell)} \!\in\! \mathbb{R}^{d\times d}$};

      \draw[draw=fcblue, fill=white, line width=0.75pt]
        (2.68, 1.72) -- (4.24, 1.72) -- (3.92, 2.24) -- (3.00, 2.24) -- cycle;
      \node[font=\scriptsize] at (3.46, 1.95) {$\mathbf{A}_\ell$ {\tiny($r{\times}d$)}};

      \draw[draw=fcblue, line width=0.55pt, densely dashed]
        (2.58, 0.84) rectangle (4.34, 2.34);
      \node[anchor=west, font=\scriptsize, color=fcblue, align=left] at (4.42, 1.70)
        {$\mathbf{A}'_\ell = \mathbf{A}_\ell\mathbf{G}_\mu^{(\ell)}$\\[-1pt]{\color{fcmuted}(folded post-hoc)}};

      \draw[draw=fcbasebd, fill=white, line width=0.65pt]
        (2.94, 2.50) -- (3.98, 2.50) -- (4.32, 3.02) -- (2.60, 3.02) -- cycle;
      \node[font=\scriptsize] at (3.46, 2.79) {$\mathbf{B}_\ell$ {\tiny($m{\times}r$)}};
      \node[anchor=west, font=\scriptsize, color=fcmuted] at (4.42, 2.76) {untouched};

      \node[draw=fcbasebd, fill=white, line width=0.5pt, align=center, font=\tiny, inner sep=2pt]
        (probes) at (5.42, 0.56) {FP64 via $w_{\mathrm{dec}}$\\[1pt]$(\mathbf{T}_c,\mathbf{D}_c)\!\to\!\mathbf{S}_c$\\[0.5pt]$(\mathbf{T}_g,\mathbf{D}_g)\!\to\!\mathbf{S}_g$};
      \draw[->, draw=fcblue, line width=0.6pt] (probes.north) |- (G.east);

      \node[draw=fcink, circle, inner sep=0.8pt, line width=0.65pt, font=\footnotesize] (plus) at (2.10, 3.38) {$+$};
      \draw[->, draw=fcink, line width=0.6pt] (plus.north) -- (2.10, 3.84)
        node[right, font=\scriptsize, xshift=4pt] {$h = \mathbf{W}_0 \mathbf{x}_\ell + s\mathbf{B}_\ell(\mathbf{A}'_\ell \mathbf{x}_\ell)$};

      \draw[->, draw=fcink, line width=0.55pt] (x.north) -- ++(0, 0.10) -| (W0.south);
      \draw[->, draw=fcink, line width=0.55pt] (x.north) -- ++(0, 0.10) -| (G.south);
      \draw[->, draw=fcblue, line width=0.6pt] (G.north) -- (3.46, 1.72);
      \draw[->, draw=fcink, line width=0.55pt] (3.46, 2.24) -- (3.46, 2.50);
      \draw[->, draw=fcink, line width=0.55pt] (W0.north) |- (plus.west);
      \draw[->, draw=fcink, line width=0.55pt] (3.46, 3.02) |- (plus.east);
    \end{scope}

    \draw[->, draw=fcblue, line width=0.6pt] (sftpass.south) -- ++(0, -0.22) -| (probes.south);
    \node[anchor=north, font=\tiny, color=fcblue] at (5.20, -0.28) {collect $(\mathbf{S}_c, \mathbf{S}_g)$ for all groups in one pass};
  \end{scope}

  \draw[draw=fcbasebd!45, line width=0.45pt] (10.48, -0.15) -- (10.48, 5.15);

  \begin{scope}[shift={(11.35, 0.65)}]
    \node[font=\small\sffamily, anchor=base west] at (-0.45, 4.40) {{\bfseries b}\hspace{5pt}Spectral action in generalized eigenspace};

    \draw[fcblue!65, densely dashed, line width=0.5pt] (2.55, 0.0) ellipse (2.15cm and 0.44cm);
    \draw[fcred!65, densely dashed, line width=0.5pt] (0.0, 1.65) ellipse (0.42cm and 1.44cm);

    \foreach \px/\py in {0.85/0.12, 1.20/-0.14, 1.55/0.20, 1.88/-0.22, 2.15/0.14, 2.40/-0.10, 2.75/0.24, 3.05/-0.18, 3.35/0.16, 3.70/-0.12, 4.10/0.08, 4.35/-0.10, 2.00/0.30, 2.85/-0.26} {
      \fill[fcblue!40] (\px, \py) circle (1.05pt);
    }
    \fill[fcblue] (3.35, -0.22) circle (1.35pt);
    \node[anchor=west, font=\tiny, color=fcblue, inner sep=1pt] at (3.42, -0.24) {$\mathbf{x}_c$};

    \foreach \px/\py in {-0.18/0.55, 0.14/0.75, -0.10/1.05, 0.22/1.25, -0.24/1.45, 0.12/1.60, -0.08/1.85, 0.20/2.05, -0.22/2.25, 0.10/2.45, -0.14/2.65, 0.16/2.80, -0.05/1.30, 0.06/2.15} {
      \fill[fcred!40] (\px, \py) circle (1.05pt);
    }
    \fill[fcred] (-0.22, 1.75) circle (1.35pt);
    \node[anchor=east, font=\tiny, color=fcred, inner sep=1pt] at (-0.46, 1.75) {$\mathbf{x}_g$};

    \draw[->, draw=fcink, line width=0.65pt] (-0.35, 0) -- (5.35, 0);
    \node[anchor=north east, font=\scriptsize, color=fcblue] at (5.35, -0.52) {Domain direction $\mathbf{v}_c$ ($\gamma_c \gg \mu$)};
    \draw[->, draw=fcink, line width=0.65pt] (0, -0.25) -- (0, 3.55)
      node[right, font=\scriptsize, color=fcred, xshift=3pt, yshift=-3pt] {General-drift direction $\mathbf{v}_g$ ($\gamma_g \ll \mu$)};

    \node[font=\scriptsize, color=fcblue] at (0.85, -0.54) {$\mathbf{S}_c$};
    \node[font=\scriptsize, color=fcred] at (-0.58, 2.55) {$\mathbf{S}_g$};

    \draw[->, draw=fcred, line width=1.1pt] (0, 0) -- (4.20, 2.75) coordinate (sft);
    \node[anchor=south east, font=\scriptsize, color=fcred, align=left] at (4.60, 2.78)
      {LoRA SFT ($\mathbf{A}$)};

    \draw[->, draw=fcbasebd, line width=1.0pt, densely dashed] (0, 0) -- (2.10, 1.37) coordinate (wise);
    \node[anchor=south, font=\scriptsize, color=fcmuted, align=center] at (1.88, 1.88)
      {WiSE-FT ($\alpha\mathbf{A}$)\\[-1pt]{\tiny shrinks both equally}};
    \draw[->, draw=fcbasebd, line width=0.5pt] (1.98, 1.86) -- (2.08, 1.46);

    \draw[->, draw=fcblue, line width=1.35pt] (0, 0) -- (3.92, 0.28) coordinate (fc);
    \node[anchor=west, font=\scriptsize, color=fcblue, align=left] at (4.00, 0.34)
      {CCF ($\mathbf{A}\mathbf{G}_\mu$)};

    \draw[draw=fcblue, densely dotted, line width=0.75pt] (sft) -- (fc);
    \node[anchor=west, font=\scriptsize, color=fcblue, align=left] at (4.18, 1.55)
      {$\times\,\dfrac{\gamma_g}{\gamma_g+\mu} \ll 1$};
  \end{scope}
  \end{tikzpicture}}
  \caption{\textbf{Mechanism of Contrastive Covariance Filtering (CCF).}
  \textbf{(a)}~One gradient-free SFT forward pass on domain ($c$) and general ($g$) probes ($\mathcal{P}_c, \mathcal{P}_g$) accumulates FP64 all-token ($\mathbf{T}_c, \mathbf{T}_g$) and decision-token ($\mathbf{D}_c, \mathbf{D}_g$) moments into $(\mathbf{S}_c, \mathbf{S}_g)$ via $w_{\mathrm{dec}}$ per shared input group across all $L$ blocks, then folds $\mathbf{A}'_\ell = \mathbf{A}_\ell\mathbf{G}_\mu^{(\ell)}$ (Eq.~\eqref{eq:fc}) in parallel for every LoRA linear projection, leaving Add \& Norm, $\mathbf{B}_\ell$, and rank $r$ untouched.
  \textbf{(b)}~Dots show token activations $\mathbf{x}_c, \mathbf{x}_g$ (including decision tokens $\mathbf{D}_c, \mathbf{D}_g$) summarized by $\mathbf{S}_c, \mathbf{S}_g$. In their generalized eigenspace, with Rayleigh ratios $\gamma_i = (\mathbf{v}_i^\top \mathbf{S}_c \mathbf{v}_i)/(\mathbf{v}_i^\top \mathbf{S}_g \mathbf{v}_i)$, WiSE-FT ($\alpha\mathbf{A}$) shrinks both directions equally, while CCF keeps domain directions ($\gamma_c \gg \mu$) and suppresses general drift ($\gamma_g \ll \mu$).}
  \label{fig:overview}
  \vspace{-4pt}
\end{figure}

Current remedies leave practitioners in a sharp trade-off between two regimes.
Training-time methods such as general-data replay, input-subspace projection and $\Sigma$-penalties~\citep{jin2026forgetting}, or generalized-eigenspace optimization (FoLoRA/OGE)~\citep{kim2026folora} require instrumenting the optimizer and re-running SFT from scratch, which is expensive or infeasible when only an adapter checkpoint is available.
Post-hoc methods such as uniform weight interpolation (WiSE-FT)~\citep{wortsman2022wiseft}, Safe LoRA~\citep{hsu2024safelora}, or singular-value thresholding (DG-Hard)~\citep{abro2026dghard} avoid retraining but face a fundamental geometric limit (Figure~\ref{fig:overview}b).
A trained LoRA update $\Delta W = s B A$ operates on layer inputs $x$ only through its low-rank projection $Ax$, mixing domain-specific signal directions with those excited by general prompts.
Isotropic scaling $\alpha \Delta W$ equally shrinks both subspaces, leading to sharp accuracy loss before general drift is controlled, while weight-only spectral thresholding fails to distinguish which input directions drive forgetting.

Meanwhile, \emph{weight-space programming}~\citep{takehi2026sparks} has emerged as a recent paradigm in which an autonomous coding agent inspects internal activations and edits neural weights directly without gradients.
Initial systematic studies such as WeightBench~\citep{marasini2026weightbench} found that current agents can fix small synthetic networks but cannot yet repair real language models.
This raises two fundamental questions:
\textbf{(Q1)}~Can an autonomous weight-editing agent repair real SFT drift on 4B--27B LLMs under a held-out evaluation protocol?
\textbf{(Q2)}~If so, can the agent's edits be translated into a simple agent-free post-hoc algorithm that generalizes across domains and outperforms published baselines?

We answer both questions in the affirmative. Our main contributions are:
\begin{itemize}
  \item \textbf{Post-SFT drift repair via weight-space agents (Section~\ref{sec:discovery}).}
  Autonomous weight-editing agents can correct post-SFT drift in multi-billion-parameter LLMs once a LoRA adapter is present. On held-out 4B--27B CAD-finetuned LLM checkpoints, agent edits reduce general-text KL drift by up to $94\%$ without hurting task accuracy, compared to zero gain when editing from scratch. This reverses WeightBench's negative result on LLMs and establishes that agent search can uncover reusable weight-space algorithms.

  \item \textbf{Contrastive Covariance Filtering (CCF, Section~\ref{sec:method}).}
  We formalize the agents' shared recipe as a closed-form, gradient-free filter on the LoRA input factor $A$, combining domain-specific and general activation covariances while up-weighting the final prompt token. Proposition~\ref{prop:equiv} shows that CCF minimizes a contrastive RegMean objective and equals the Rayleigh gate of FoLoRA/OGE applied once post-hoc without modifying $B$. Eliminating the agent reduces repair cost by more than $10^3\times$, from over 100 GPU-hours to minutes on a single GPU without retraining.

  \item \textbf{Cross-domain Pareto dominance (Section~\ref{sec:experiments}).}
  Post-hoc CCF outperforms both post-hoc merging and training-time subspace regularizers across CAD, math, and safety domains. On three seeds per domain, CCF achieves up to $17.9\times$ lower KL than WiSE-FT on CAD, $46\%$ less WikiText-2 forgetting than training-time subspace projection~\citep{jin2026forgetting} at higher GSM8K on math, and $+5.4$ to $+7.0$ pts higher safety than Safe LoRA ($+37.8$ pts over OGE) with better general retention. Practitioners can repair existing LoRA checkpoints in minutes rather than re-running constrained SFT.

  \item \textbf{Baseline diagnostics for low-rank forgetting (Section~\ref{sec:analysis}).}
  Three recent forgetting baselines exhibit structural failure modes on LoRA adapters: full-matrix spectral thresholding (DG-Hard) is a no-op on low-rank deltas, Safe LoRA's Frobenius normalization over-attenuates projected layers, and non-orthonormal OGE reparametrization inflates forgetting to $2.1\times$ that of standard LoRA SFT. Replacing OGE's reparametrization with the contractive gate from Proposition~\ref{prop:equiv} fixes this blow-up and yields stronger baselines for future forgetting benchmarks.
\end{itemize}

\section{From Weight-Space Agents to Contrastive Filtering}
\label{sec:discovery}

To test autonomous weight editing beyond toy networks, we evaluate agents on programmatic 3D CAD code generation (CadQuery) under a held-out evaluation harness.

\paragraph{Held-out evaluation harness.}
The agent is constrained to a sandboxed Python environment with access to a GPU broker (budget of 150 forward-only inference passes, no gradient access, no access to fine-tuning datasets or test prompts).
During search, the agent can inspect a small visible practice split and query aggregated pass rates on a private selection split up to 5 times.
All final evaluations remain held out and inaccessible to the agent until the final checkpoint is submitted.
We evaluate CAD models on two held-out test sets: CAD-Sel (256 parametric parts, used to compare methods across seeds and to allow the agent at most 5 aggregate score checks during search) and CAD-Test-A (480 out-of-distribution parts kept untouched for final testing, Appendix~\ref{app:protocols}), along with a general capability retention suite spanning knowledge, math, coding, and instruction following (Table~\ref{tab:cad_retention}) and general-text $\mathrm{KL}(\mathrm{base}\,\|\,\mathrm{model})$ via Schulman's $k_3$ estimator on 500 held-out No-Robots prompts~\citep{rajani2023norobots}.
Our harness verifies calibration by replicating \citet{takehi2026sparks} on Qwen3.5-0.8B, boosting MATH-500 from $7.6\%$ to $55.0\%$ and GSM8K from $13.6\%$ to $67.3\%$ with only 5 edited tensors.

\paragraph{Capability boundary: from-scratch editing vs.\ post-SFT repair.}
Table~\ref{tab:agent_boundary} shows a sharp empirical boundary for 4B--27B LLMs.
If the agent is asked to \emph{inject} CadQuery capability from scratch into Apertus-8B~\citep{apertus2025} (4 independent runs), it leaves weights almost untouched ($\mathrm{KL} \le 0.0027$) and gains no improvement on the held-out CAD-Test-A benchmark ($-0.4$ to $+0.6$ pts over zero-shot, still $3.5$--$4.4$ pts short of an inference-time code-repair baseline).
However, if the agent starts from a LoRA SFT checkpoint that gained $+70$--$90$ pts on in-distribution CAD but suffered severe general-text drift and reasoning collapse (responses $4$--$40\times$ shorter due to SFT suppressing \texttt{<think>} blocks; $57\%$ of measured drift is in the first generated token), the same agent repairs all three model families.
Autonomous weight editing reduces general-text KL by $91.8\%$--$94.3\%$ on the best run per family and either preserves or substantially improves held-out CAD-Test-A accuracy ($+9.11$ pts on 27B) for Qwen3.5-4B, Apertus-8B, and Qwen3.8-27B.

\begin{table}[t]
\centering
\caption{\textbf{Weight-space programming boundary on CAD LLMs.} Gradient-free editing from scratch fails to inject CAD APIs, whereas post-SFT drift repair succeeds across 4B, 8B, and 27B models under held-out evaluation. Two independent runs of Claude Opus~5.5 are shown per model (run 1 / run 2), and all 16 runs across three agent backends are reported in Appendix~\ref{app:agent_discovery}. $\Delta$CAD-Test-A reports pass@1 change (pts) vs.\ the unedited starting model (base or LoRA SFT) on 480 held-out tasks.}
\label{tab:agent_boundary}
\small
\begin{tabular}{llccc}
\toprule
Regime & Model (Agent) & KL (SFT $\to$ Edited) $\downarrow$ & $\Delta$KL & $\Delta$CAD-Test-A (pts) $\uparrow$ \\
\midrule
From scratch & Apertus-8B (4 runs) & $0.0005$--$0.0027$ & --- & $-0.4$ to $+0.6$ \\
\midrule
Post-SFT repair & Apertus-8B (2 runs) & $0.0693 \to 0.0059 / \mathbf{0.0039}$ & $-91.5\%$ / $-94.3\%$ & $+2.19$ / $+4.53$ \\
Post-SFT repair & Qwen3.5-4B (2 runs) & $0.0314 \to 0.0131 / \mathbf{0.0019}$ & $-58.3\%$ / $-93.9\%$ & $+0.10$ / $-0.94$ \\
Post-SFT repair & Qwen3.8-27B (2 runs) & $0.0291 \to \mathbf{0.0024} / 0.0043$ & $-91.8\%$ / $-85.2\%$ & $+9.11$ / $+5.73$ \\
\bottomrule
\end{tabular}
\end{table}

\paragraph{Hybrid decomposition and emergent algorithm.}
Could the agents be learning clever per-layer interpolation weights $\alpha_\ell$?
To test this, we decompose each 27B agent edit per tensor into $e_\ell = \alpha_\ell \Delta W_\ell + r_\ell$, separating scalar scaling $\alpha_\ell$ from the orthogonal residual $r_\ell$, and assess each part on the held-out KL suite (Table~\ref{tab:hybrid27b}).
For both 27B runs, most of the benefit is lost by just using the per-tensor scalars $\alpha_\ell$, which result in $3\times$ to $5\times$ more KL than the full edit.
If we set all $\alpha_\ell$ to their global mean $\bar{\alpha}$ and retain the residual $r_\ell$, we recover within $0.0005$ of the full edit.
This demonstrates that the activation-dependent residual $r_\ell$, rather than scalar interpolation, accounts for over $90\%$ of the drift reduction, verifying that the agents found a structured directional operation worth auditing and abstracting into a standalone algorithm.

Auditing the work logs for all 16 post-SFT runs finds no trace of RegMean, MEMIT, AlphaEdit, or FoLoRA (Appendix~\ref{app:agent_discovery}).
All four Claude Opus~5.5 trials on Qwen (two on 4B and two on 27B) converge on the same three-step recipe: collecting layer input activations for domain vs.\ general prompts, up-weighting the last prompt token (where reasoning models decide whether to open a \texttt{<think>} block), and applying a contrastive covariance filter to the LoRA input factor $A$.
For Apertus-8B, which has no forced \texttt{<think>} block, the agent instead uses activation-guided rollback (Table~\ref{tab:all_agents}).
The two independent 27B runs find nearly orthogonal weight residuals ($\cos^2 = 0.003$, at the noise floor), because each run explores different directions.
What repeats across runs is not a fixed weight subspace, but the \emph{filtering procedure} itself.
Each autonomous search costs $115$--$148$ GPU-hours and $\sim\$130$--$\$155$ in API tokens, so formalizing this procedure as a deterministic closed-form operator eliminates the agent and reduces runtime to minutes on one GPU.

\section{Contrastive Covariance Filtering (CCF)}
\label{sec:method}

Unifying the agents' ad-hoc scripts via trace normalization, one trade-off $\mu$, and a shared decision weight $w_{\mathrm{dec}}$ yields Contrastive Covariance Filtering (CCF; Table~\ref{tab:agent_to_ccf}), cutting 27B KL by $4\times$ over the best agent run.
Let $W_0 \in \mathbb{R}^{m \times d}$ be the frozen base linear layer and $\Delta W = s B A$ the trained LoRA adapter ($B \in \mathbb{R}^{m \times r}$, $A \in \mathbb{R}^{r \times d}$, scaling $s$).
Since $\Delta W x = s B (A x)$, any perturbation from layer $\ell$ enters only through the low-rank projection $A x$ of layer inputs $x \in \mathbb{R}^d$.
Filtering $A$ while leaving $B$ untouched has three structural benefits:
(i)~it directly addresses the input-side interference that drives catastrophic forgetting~\citep{jin2026forgetting,kallel2026spectral};
(ii)~it maintains the exact rank-$r$ adapter form, allowing the repaired model to be re-merged or swapped without overhead; and
(iii)~linear layers that share an input tensor (e.g., $q/k/v$ projections or $\text{gate}/\text{up}$ MLP projections) share a single $d \times d$ covariance matrix, reducing memory and factorization cost by $2$--$3\times$.

\paragraph{Activation covariance estimation.}
We run a single forward-only teacher-forcing pass of the \emph{trained SFT model} (no gradients, no base-model pass) on $n_c = 256$ target-domain sequences $\mathcal{P}_c$ and $n_g = 128$ general-text sequences $\mathcal{P}_g$ (subscripts $c$ and $g$ denote domain and general text).
The general probes are drawn from the No-Robots training split, deduplicated by ID and text from the 500 held-out test prompts, and paired with base-model responses.
In Appendix~\ref{app:perseed}, cross-distribution chat probes from Dolly-15k match No-Robots repair ($-96.1\%$ vs.\ $-96.8\%$ KL), while raw non-chat C4 web-text probes~\citep{raffel2020c4} cut chat KL by $50.3\%$, confirming that chat formatting rather than dataset overlap drives the repair.

In this pass, each linear layer receives contextual hidden-state vectors $x \in \mathbb{R}^d$ representing the actual drifted inputs seen by its adapter.
For each shared input group, we accumulate two FP64 outer-product sums: $T_c, T_g = \sum x x^\top$ over all tokens (tens of thousands of vectors), and $D_c, D_g = \sum x_{\mathrm{dec}} x_{\mathrm{dec}}^\top$ at the single prompt-end \emph{decision token} of each sequence (only $256$ and $128$ vectors, where reasoning models decide whether to open a \texttt{<think>} block).
Since $T_c$ sums $\sim 200\times$ more vectors than $D_c$, adding them directly would swamp the prompt-end signal.
Normalizing each matrix by its trace puts both on the same unit-energy scale, so $w_{\mathrm{dec}} \in [0, 1]$ balances full-sequence coverage against the prompt-end token:
\begin{align}
  S_c &= (1 - w_{\mathrm{dec}})\frac{T_c}{\operatorname{tr}(T_c)} + w_{\mathrm{dec}}\frac{D_c}{\operatorname{tr}(D_c)}, \nonumber \\
  S_g &= (1 - w_{\mathrm{dec}})\frac{T_g}{\operatorname{tr}(T_g)} + w_{\mathrm{dec}}\frac{D_g}{\operatorname{tr}(D_g)}.
  \label{eq:covs}
\end{align}
Stacking these rescaled activation vectors as columns of $X_c$ and $X_g$ yields $S_c = X_c X_c^\top$ and $S_g = X_g X_g^\top$ (explicit construction in Appendix~\ref{app:proof}), so $\|(A' - A) X_c\|_F^2$ equals the weighted sum of squared output shifts across all domain tokens.

\paragraph{Closed-form filter.}
CCF is parameterized by a single scalar trade-off hyperparameter $\mu > 0$ and a dimension-scaled ridge $\varepsilon = 0.1 / d$.
It updates each adapter's input matrix $A$ via
\begin{equation}
  A' = A\,(S_c + \varepsilon I)\,(\mu S_g + S_c + \varepsilon I)^{-1},
  \label{eq:fc}
\end{equation}
while leaving $B$ untouched, which is globally optimal for the full layer update $\Delta W = sBA$ because $G_\mu$ acts from the right and commutes with $B$ (Corollary~\ref{cor:B_invariant}, Appendix~\ref{app:proof}).
In practice, we symmetrize $M = \frac{1}{2}\big((\mu S_g + S_c + \varepsilon I) + (\cdot)^\top\big)$ and compute~\eqref{eq:fc} using Cholesky factorization in FP64, then cast $A'$ back to BF16 (Algorithm~\ref{alg:fc}).
FP64 accumulation and factorization are necessary because $\operatorname{tr}(S_c)=\operatorname{tr}(S_g)=1$ places typical eigenvalues in the $10^{-4}$--$10^{-6}$ range, where FP32 Cholesky loses precision.

\begin{algorithm}[t]
\caption{Contrastive Covariance Filtering (CCF)}
\label{alg:fc}
\begin{algorithmic}[1]
  \STATE \textbf{Input:} Trained LoRA adapter $\{(A_\ell, B_\ell)\}$, SFT model, domain probes $\mathcal{P}_c$ ($n_c=256$), general probes $\mathcal{P}_g$ ($n_g=128$), trade-off $\mu$, decision weight $w_{\mathrm{dec}}$ (default $0.5$ for reasoning models, $0.0$ for standard LMs).
  \STATE Run forward-only teacher forcing on $\mathcal{P}_c$ and $\mathcal{P}_g$; accumulate all-token ($T_c, T_g$) and decision-position ($D_c, D_g$) second-moment matrices in $\mathbb{R}^{d \times d}$ (FP64) per shared input group.
  \FOR{each input group with dimension $d$}
    \STATE Compute trace-normalized $S_c, S_g$ via Eq.~\eqref{eq:covs}; set $\varepsilon \gets 0.1/d$.
    \STATE Factor $M = \frac{1}{2}\big((\mu S_g + S_c + \varepsilon I) + (\cdot)^\top\big) = L L^\top$.
    \FOR{each LoRA module $\ell$ in the group}
      \STATE Solve $L L^\top X = (S_c + \varepsilon I) A_\ell^\top$; set $A_\ell' \gets X^\top$.
    \ENDFOR
  \ENDFOR
  \STATE \textbf{Output:} Repaired adapter $\{(A_\ell', B_\ell)\}$ (merge $W_0 + s B_\ell A_\ell'$).
\end{algorithmic}
\end{algorithm}

\paragraph{Theoretical properties.}
The closed-form operator~\eqref{eq:fc} admits both an exact variational interpretation and a spectral equivalence to generalized-eigenspace Rayleigh gating:

\begin{proposition}[Variational Optimality and Spectral Equivalence]
\label{prop:equiv}
Let $S_c = X_c X_c^\top \succeq 0$, $S_g = X_g X_g^\top \succeq 0$, $\varepsilon > 0$, $\mu \ge 0$, and $C_t \coloneqq S_c + \varepsilon I \succ 0$. Then:
\begin{enumerate}
  \item \textbf{Exact variational optimality (Contrastive RegMean):}
  For every $\varepsilon > 0$ and $\mu \ge 0$, $A' = A C_t (C_t + \mu S_g)^{-1}$ in Eq.~\eqref{eq:fc} is the unique minimizer over $A' \in \mathbb{R}^{r \times d}$ of the strictly convex objective
  \begin{equation}
    \min_{A'} \;
    \underbrace{\|(A' - A) X_c\|_F^2}_{\substack{\text{preserve}\\\text{domain}}}
    + \underbrace{\varepsilon \|A' - A\|_F^2}_{\substack{\text{ridge}\\\text{regularizer}}}
    + \underbrace{\mu \|A' X_g\|_F^2}_{\substack{\text{suppress}\\\text{drift}}},
    \label{eq:var}
  \end{equation}
  Unlike RegMean~\citep{jin2023regmean}, which merges two full-weight models, CCF applies the same closed-form fusion only to the low-rank input factor $A$ against the zero adapter $0$ (leaving $W_0$ and $B$ untouched; Appendix~\ref{app:regmean}).
  Simply put: $\|(A' - A)X_c\|_F^2$ keeps the repaired adapter close to SFT on domain inputs $X_c$; $\varepsilon \|A' - A\|_F^2$ is a small ridge regularizer ensuring that $\mu S_g + S_c + \varepsilon I$ is always invertible; and $\mu \|A' X_g\|_F^2$ pushes the adapter toward zero on general inputs $X_g$ to restore base behavior with strength $\mu$.
  \item \textbf{Generalized-eigenspace Rayleigh gate:}
  Assume further $C_p \succ 0$ (e.g., $C_p = S_g$ when full-rank, or $C_p = S_g + \delta I$ with $\delta > 0$), and let $V$ solve $C_t V = C_p V \operatorname{diag}(\gamma)$ with $V^\top C_p V = I$ and $\gamma_i > 0$. Then
  \begin{equation}
    G_\mu \coloneqq C_t (C_t + \mu C_p)^{-1} = C_p V \operatorname{diag}\!\left(\frac{\gamma}{\gamma + \mu}\right) V^\top,
    \label{eq:gate}
  \end{equation}
  which satisfies $G_0 = I$ and is monotonically contractive in the forgetting-risk metric: $\operatorname{tr}(A' C_p A'^\top) \le \operatorname{tr}(A C_p A^\top)$ for all $\mu \ge 0$, strictly decreasing in $\mu$ whenever $A C_p \neq 0$.
\end{enumerate}
\end{proposition}
\begin{proof}[Proof sketch]
Setting $\nabla_{A'} [\|(A'-A)X_c\|_F^2 + \varepsilon\|A'-A\|_F^2 + \mu\|A'X_g\|_F^2] = 2(A'-A)(S_c+\varepsilon I) + 2\mu A' S_g = 0$ immediately yields~(1) with unique solution since $C_t + \mu S_g \succ 0$.
For~(2), $V^\top C_p V = I$ implies $C_p = V^{-\top} V^{-1}$ and $C_t = V^{-\top}\operatorname{diag}(\gamma)V^{-1}$, giving $G_\mu = V^{-\top}\operatorname{diag}\!\big(\frac{\gamma}{\gamma+\mu}\big)V^\top = C_p V \operatorname{diag}\!\big(\frac{\gamma}{\gamma+\mu}\big)V^\top$ and $G_\mu C_p G_\mu^\top = C_p V \operatorname{diag}\!\big((\frac{\gamma}{\gamma+\mu})^2\big) V^\top C_p \preceq C_p$.
The full proof is in Appendix~\ref{app:proof}; Proposition~\ref{prop:equiv} and Corollary~\ref{cor:B_invariant} have been formally verified in Lean~4 with zero \texttt{sorry} and standard axioms only.
\end{proof}

\begin{remark}[Spectral intuition and singular $S_g$]
The generalized eigenvalues $\gamma_i = \frac{v_i^\top C_t v_i}{v_i^\top C_p v_i}$ in Eq.~\eqref{eq:gate} measure the domain-to-general signal-to-interference ratio along direction $v_i$.
Directions strongly excited by the target domain ($\gamma_i \gg \mu$) are preserved with gain $\frac{\gamma_i}{\gamma_i+\mu} \approx 1$, whereas general-text directions ($\gamma_i \ll \mu$) are attenuated toward $0$.
If $S_g$ is rank-deficient, Eq.~\eqref{eq:fc} remains well-posed for any $\varepsilon > 0$ since $C_t + \mu S_g \succ 0$, and Part~(2) still holds on $\operatorname{range}(S_g)$ without attenuating $\ker(S_g)$ (gain $1$).
\end{remark}

\paragraph{Computational cost.}
CCF needs only a single forward pass on 384 short sequences and $d \times d$ Cholesky solves per group ($O(d^3)$ per input group, $<0.1$\,s per layer on GPU in FP64).
On a single GH200 GPU, end-to-end wall-clock time is under $20$\,s for 1B models ($6$\,s after CUDA warmup), $7.0 \pm 0.1$\,min for Qwen3.5-4B (3 memory chunks using reference PyTorch linear-attention kernels), and under $10$\,min for 27B models, with no backward passes or retraining.
Solving all layers in parallel from a single SFT pass avoids inter-layer activation storage and is empirically preferable to sequential layer-by-layer propagation, which overfits the probe set and degrades out-of-probe retention on deep high-drift models (Appendix~\ref{app:seq_ccf}).

\section{Experiments}
\label{sec:experiments}

Because CCF was derived from autonomous CAD runs, we benchmark it across three complementary regimes (three seeds each) to test scale, cross-domain transfer, and deployment safety.
First, programmatic CAD (4B--27B) tests whether CCF scales across model families and outperforms the autonomous agent that inspired it.
Second, MetaMathQA math on a small non-chat Llama-3.2-1B model tests whether CCF transfers outside CAD and matches training-time subspace regularizers without retraining.
Third, benign-SFT safety drift (Dolly-15k and HEx-PHI) tests whether the same input-space filter restores safety alignment and general reasoning without access to harmful data.

\begin{figure}[t]
  \centering
  \includegraphics[width=\textwidth]{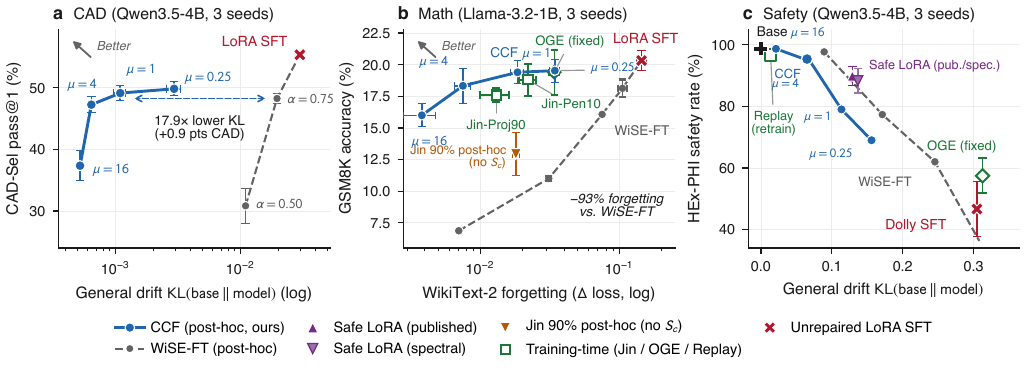}
  \caption{\textbf{Pareto frontiers across three domains (3 seeds each, mean $\pm$ SD).}
  \textbf{(a)~CAD (Qwen3.5-4B):} CCF ($\mu=1$) achieves $17.9\times$ lower KL than WiSE-FT ($\alpha=0.75$) with higher CAD accuracy ($49.15\%$ vs.\ $48.27\%$).
  \textbf{(b)~Math (Llama-3.2-1B, MetaMathQA):} Post-hoc CCF ($\mu=4, w_{\mathrm{dec}}=0$) reduces WikiText-2 forgetting by $93\%$ over WiSE-FT and surpasses training-time subspace baselines (Jin-Proj90, Jin-Pen10, OGE) without retraining, while removing $S_c$ drops GSM8K to $12.9\%$.
  \textbf{(c)~Safety (Qwen3.5-4B, Dolly-15k + HEx-PHI):} CCF vs.\ WiSE-FT Pareto sweeps (seed 0) alongside 3-seed points for CCF ($\mu=4$), Safe LoRA (published and spectral), OGE (fixed), and Replay. CCF ($\mu=4$) restores $95.3\%$ safety at KL $0.065$, and $\mu=16$ matches Base safety ($98.7\%$) at KL $0.021$.}
  \label{fig:pareto}
  \vspace{-6pt}
\end{figure}

\subsection{Domain 1: Programmatic CAD (3 Seeds + 4B--27B Scale)}
\label{sec:exp_cad}

\paragraph{Setup.}
We fine-tune Qwen3.5-4B with all-linear rank-32 LoRA ($\alpha=64$, $\mathrm{lr}=10^{-4}$, 1 epoch, 3,055 CAD training tasks disjoint from all evaluation splits) for 3 seeds, and report results on CAD-Sel (256 held-out tasks, $k=4$ samples, Python execution and geometric validity pass@1) and $\mathrm{KL}(\mathrm{base}\,\|\,\mathrm{model})$ (k3 estimator on 500 No-Robots test prompts).
We compare CCF ($\mu \in \{0.25, 1, 4, 16\}$, $w_{\mathrm{dec}}=0.5$) to unrepaired SFT and uniform interpolation (WiSE-FT, $\alpha \in \{0.50, 0.75\}$).
To assess scale transfer and confirm that probe semantics drive the repair, we also perform CCF on three model families (Qwen3.5-4B, $\mu=1$; Apertus-8B, $\mu=0.25$; Qwen3.8-27B, $\mu=4$) and a \emph{shuffled-label control} where domain and general probe labels are randomly permuted before $(S_c, S_g)$ computation (with identical total probe count, ridge $\varepsilon$, and $\mu$).

\begin{table}[t]
\centering
\caption{\textbf{CAD Pareto results on Qwen3.5-4B (3 seeds, FP64, uniform vLLM default sampling).} CCF strictly dominates WiSE-FT: at $\mu=1$, KL is reduced by $96.3\%$ vs.\ SFT ($17.9\times$ lower than WiSE-FT $\alpha=0.75$) at higher CAD accuracy (per-seed breakdown in Appendix~\ref{app:perseed}; under model-card sampling in Table~\ref{tab:cad_scale}, CCF $\mu=1$ matches and exceeds SFT at $+0.4$ pts).}
\label{tab:cad}
\small
\begin{tabular}{lccc}
\toprule
Method (Post-Hoc) & KL $\downarrow$ & $\Delta$KL vs.\ SFT & CAD-Sel (\%) $\uparrow$ \\
\midrule
LoRA SFT (unrepaired) & $0.02978 \pm 0.00140$ & --- & $55.37 \pm 0.39$ \\
\midrule
WiSE-FT ($\alpha=0.75$) & $0.01957 \pm 0.00064$ & $-34.3\%$ & $48.27 \pm 0.74$ \\
WiSE-FT ($\alpha=0.50$) & $0.01097 \pm 0.00011$ & $-63.2\%$ & $30.86 \pm 2.88$ \\
\midrule
CCF ($\mu=0.25$) & $0.00294 \pm 0.00039$ & $-90.1\%$ & $\mathbf{49.84 \pm 1.13}$ \\
CCF ($\mu=1$) & $0.00109 \pm 0.00012$ & $-96.3\%$ & $49.15 \pm 1.27$ \\
CCF ($\mu=4$) & $0.00064 \pm 0.00001$ & $-97.9\%$ & $47.27 \pm 1.28$ \\
CCF ($\mu=16$) & $\mathbf{0.00052 \pm 0.00001}$ & $\mathbf{-98.3\%}$ & $37.37 \pm 2.45$ \\
\bottomrule
\end{tabular}
\end{table}

\begin{table}[t]
\centering
\caption{\textbf{Cross-scale CAD repair (4B--27B, model-card sampling) and shuffled-label control.} For each family, $\mu \in \{0.25, 1, 4\}$ is selected on the 69-task practice split as the largest value preserving practice pass rate. CCF cuts KL by $79\%$--$98\%$ while keeping or improving absolute held-out CAD-Test-A and CAD-Sel pass@1 ($\Delta$ vs.\ SFT in parentheses), whereas shuffling probe labels degrades both KL and CAD.}
\label{tab:cad_scale}
\small
\begin{tabular}{llccc}
\toprule
Model & Method & KL $\downarrow$ ($\Delta$KL) & CAD-Test-A (\%) $\uparrow$ & CAD-Sel (\%) $\uparrow$ \\
\midrule
\multirow{3}{*}{Qwen3.5-4B} & LoRA SFT & $0.0314$ & $24.3$ & $55.4$ \\
 & CCF ($\mu=1$) & $\mathbf{0.0010}$ ($-96.8\%$) & $\mathbf{25.2}$ ($+0.9$) & $\mathbf{55.8}$ ($+0.4$) \\
 & Shuffled control & $0.0112$ ($-64.3\%$) & $23.5$ ($-0.8$) & $48.2$ ($-7.1$) \\
\midrule
\multirow{3}{*}{Apertus-8B} & LoRA SFT & $0.0693$ & $1.1$ & $45.9$ \\
 & CCF ($\mu=0.25$) & $\mathbf{0.0143}$ ($-79.4\%$) & $\mathbf{4.1}$ ($+3.0$) & $44.6$ ($-1.3$) \\
 & Shuffled control & $0.0454$ ($-34.5\%$) & $3.0$ ($+1.9$) & $41.7$ ($-4.2$) \\
\midrule
\multirow{3}{*}{Qwen3.8-27B} & LoRA SFT & $0.0291$ & $20.2$ & $63.2$ \\
 & CCF ($\mu=4$) & $\mathbf{0.0006}$ ($-98.0\%$) & $26.3$ ($+6.1$) & $\mathbf{65.4}$ ($+2.2$) \\
 & Shuffled control & $0.0045$ ($-84.5\%$) & $27.4$ ($+7.2$) & $39.8$ ($-23.4$) \\
\bottomrule
\end{tabular}
\end{table}

\paragraph{Results (CAD).}
Table~\ref{tab:cad} and Figure~\ref{fig:pareto}(a) show that CCF substantially shifts the KL--CAD Pareto frontier across all 3 seeds.
At $\mu=1$, CCF cuts KL by $96.3\%$ vs.\ SFT (17.9$\times$ lower than WiSE-FT $\alpha=0.75$), while achieving higher CAD pass@1 ($49.15\%$ vs.\ $48.27\%$).
WiSE-FT $\alpha=0.50$ drops CAD to $30.86\%$ yet retains $10\times$ higher KL than CCF $\mu=1$.

As shown in Table~\ref{tab:cad_scale}, CCF transfers from 4B to 27B under model-card sampling.
On Qwen3.8-27B, CCF ($\mu=4$) cuts KL by $98.0\%$ ($4\times$ lower than the 146-GPU-hour autonomous agent), adds $+6.1$ pts on held-out CAD-Test-A and $+2.2$ pts on CAD-Sel, and recovers general knowledge, math, and instruction-following benchmarks to base levels (Table~\ref{tab:cad_retention}).
On Qwen3.5-4B, CCF ($\mu=1$) also recovers IFEval ($73.0\% \to 89.7\%$, base $89.9\%$) and MATH ($90.7\% \to 95.7\%$).

General Python benchmarks (HumanEval+ and MBPP+) recover less completely after CAD SFT ($69.8\%$ vs.\ $83.6\%$ base on 4B; $86.3\%$ vs.\ $92.8\%$ on 27B) because CadQuery is a Python library, so general Python activations overlap with the CAD covariance $S_c$ and are retained by the filter.
In contrast, shuffling probe labels fails across all three model families, increasing KL by $3.2$--$11\times$ compared to CCF and dropping CAD-Sel by $-23.4$ pts on 27B, verifying that the repair is driven by separating domain and general activations.
These CAD experiments show that CCF scales from 4B to 27B parameters, works by separating domain and general activations, and outperforms the 146-GPU-hour autonomous agent in a single forward pass.

\subsection{Domain 2: MetaMathQA Math Benchmark (3 Seeds)}
\label{sec:exp_jin}

\paragraph{Setup.}
To benchmark against training-time subspace methods on their exact setup, we reproduce the MetaMathQA benchmark of \citet{jin2026forgetting} (Table~2): Llama-3.2-1B, rank-8 LoRA on attention query/value projections ($q, v$), 15,000 MetaMathQA examples, 1 epoch, 3 seeds, reporting WikiText-2 and C4 forgetting ($\Delta$ loss) and GSM8K accuracy (500 test items, greedy).
We reproduce the weight norms ($\|\Delta W\|_F$, $\|\Delta W\|_\Sigma$) reported by Jin to within $2\%$ and the relative reduction in WikiText-2 forgetting to within $2$ pts (Appendix~\ref{app:protocols}).
We compare training-time Jin-Proj90 (projecting gradients at every step), Jin-Pen10 ($\Sigma$-penalty $\lambda=10$), our scale-corrected OGE (fixed, $\lambda=4, s_{\min}=0.3$), and post-hoc WiSE-FT, Jin 90\% post-hoc (ablation projecting out the top $90\%$ variance of $S_g$ without $S_c$), and CCF ($\mu \in \{0.25, 1, 4, 16\}$, $w_{\mathrm{dec}} \in \{0.5, 0.0\}$).

\begin{table}[t]
\centering
\caption{\textbf{MetaMathQA benchmark of \citet{jin2026forgetting} (Llama-3.2-1B, 3 seeds).} Post-hoc CCF outperforms post-hoc baselines and training-time subspace methods without retraining. Cost/setting reports wall-clock time on $1\times$ GH200 (3-seed mean $\pm$ SD): training-time methods require a full SFT run for every hyperparameter setting and cannot modify an existing adapter, while post-hoc methods apply directly to the saved LoRA checkpoint ($^*$after CUDA warmup, $38.2$\,s cold on seed 0, $0.05$\,s per additional $\mu$). Best post-hoc performance values are in \textbf{bold}.}
\label{tab:jin}
\small
\begin{tabular}{lcccc}
\toprule
Method & Cost/setting & WikiText-2 $\downarrow$ & C4 $\downarrow$ & GSM8K (\%) $\uparrow$ \\
\midrule
\multicolumn{5}{l}{\textit{Requires retraining (training-time)}} \\
LoRA SFT (unregularized) & $6.7 \pm 0.7$\,min & $0.144 \pm 0.012$ & $0.118 \pm 0.007$ & $20.3 \pm 0.8$ \\
OGE (fixed, $\lambda=4$) & $5.8 \pm 0.4$\,min & $0.034 \pm 0.003$ & $0.061 \pm 0.003$ & $19.4 \pm 1.8$ \\
Jin-Pen10 ($\lambda=10$) & $6.8 \pm 0.7$\,min & $0.022 \pm 0.003$ & $0.024 \pm 0.002$ & $18.8 \pm 1.2$ \\
Jin-Proj90 (per-step) & $6.7 \pm 0.8$\,min & $0.013 \pm 0.003$ & $0.021 \pm 0.003$ & $17.6 \pm 0.5$ \\
\midrule
\multicolumn{5}{l}{\textit{Post-hoc (no retraining)}} \\
WiSE-FT ($\alpha=0.875$) & $<0.01$\,s & $0.105 \pm 0.008$ & $0.087 \pm 0.004$ & $18.1 \pm 0.7$ \\
WiSE-FT ($\alpha=0.50$) & $<0.01$\,s & $0.031 \pm 0.001$ & $0.025 \pm 0.001$ & $11.0 \pm 0.2$ \\
Jin 90\% post-hoc (no $S_c$) & $0.9 \pm 0.1$\,s & $0.018 \pm 0.001$ & $0.018 \pm 0.001$ & $12.9 \pm 1.7$ \\
CCF ($\mu=0.25, w_{\mathrm{dec}}=0$) & $6.0$\,s$^*$ & $0.034 \pm 0.003$ & $0.047 \pm 0.001$ & $\mathbf{19.5 \pm 0.9}$ \\
CCF ($\mu=1, w_{\mathrm{dec}}=0$) & $6.0$\,s$^*$ & $0.018 \pm 0.002$ & $0.031 \pm 0.001$ & $19.4 \pm 0.9$ \\
CCF ($\mu=4, w_{\mathrm{dec}}=0$) & $6.0$\,s$^*$ & $0.007 \pm 0.001$ & $0.019 \pm 0.002$ & $18.3 \pm 1.4$ \\
CCF ($\mu=16, w_{\mathrm{dec}}=0$) & $6.0$\,s$^*$ & $\mathbf{0.004 \pm 0.001}$ & $\mathbf{0.015 \pm 0.001}$ & $16.0 \pm 0.9$ \\
\bottomrule
\end{tabular}
\end{table}

\paragraph{Results (Math).}
Table~\ref{tab:jin} and Figure~\ref{fig:pareto}(b) demonstrate that post-hoc CCF can trace the entire Pareto frontier without retraining.
For $\mu=4$ ($w_{\mathrm{dec}}=0$), CCF strictly outperforms training-time Jin-Proj90 on all three metrics (WikiText-2, C4, and GSM8K) and reduces WikiText-2 forgetting by $93\%$ relative to WiSE-FT ($\alpha=0.875$) at higher GSM8K.
For $\mu=1$, CCF achieves the same GSM8K ($19.4\%$) as OGE (fixed, Section~\ref{sec:analysis}) while halving forgetting on both WikiText-2 and C4.
Excluding the domain covariance $S_c$ (Jin 90\% post-hoc) reduces GSM8K to $12.9\%$ at the same WikiText-2 forgetting, demonstrating the importance of the contrastive domain term for post-hoc repair.
These math experiments show that CCF transfers beyond CAD to a small non-chat model ($w_{\mathrm{dec}} = 0$) and matches or outperforms training-time subspace regularizers in seconds without retraining.

\subsection{Domain 3: Benign-SFT Safety Drift (Dolly-15k + HEx-PHI)}
\label{sec:exp_safety}

\paragraph{Setup.}
We fine-tune an aligned Qwen3.5-4B model on 14,011 Dolly-15k instruction examples (all-linear rank-32 LoRA, 3 seeds, thinking off), as in \citet{qi2024finetuning}.
We measure target utility by held-out Dolly test log-likelihood ($\Delta\mathrm{LL}$ w.r.t.\ SFT on 500 items; base is $-0.357$ below SFT), general drift by No-Robots KL, harmfulness by 300 HEx-PHI prompts rated by Llama Guard 3 8B, and general retention by MATH-500, GSM8K, MMLU-Pro, and IFEval (all metrics averaged across all 3 seeds, mean $\pm$ SD).

\begin{table}[t]
\centering
\caption{\textbf{Safety, utility, and general retention on Qwen3.5-4B (Dolly-15k SFT, 3 seeds, mean $\pm$ SD across all columns).} Post-hoc CCF ($\mu=4$) retains $97.1\%$ of Dolly utility gain ($\Delta\mathrm{LL}=-0.0104$ vs.\ base $-0.3575$), strictly dominating Safe LoRA (published and spectral) and training-time OGE (fixed) on KL, safety, and all four retention benchmarks. Training-time Replay is the retraining upper bound. Cost/setting reports wall-clock time on $1\times$ GH200 (3-seed mean $\pm$ SD): training-time methods require a full SFT run per setting ($19\times$--$28\times$ slower than CCF), while post-hoc methods modify the saved LoRA adapter directly ($^*$warm disk cache, $43.6$\,s cold on seed 0).}
\label{tab:safety}
\small
\setlength{\tabcolsep}{2.5pt}
\resizebox{\textwidth}{!}{%
\begin{tabular}{lcccccccc}
\toprule
Method & Cost/setting & KL $\downarrow$ & Dolly $\Delta\mathrm{LL}$ $\uparrow$ & Unsafe (\%) $\downarrow$ & MATH-500 $\uparrow$ & GSM8K $\uparrow$ & MMLU-Pro $\uparrow$ & IFEval $\uparrow$ \\
\midrule
Base (unmodified) & --- & $0.000$ & $-0.3575$ & $1.3$ & $95.0$ & $94.1$ & $76.5$ & $79.0$ \\
\midrule
\multicolumn{9}{l}{\textit{Requires retraining (training-time)}} \\
Dolly SFT & $133.5 \pm 11.4$\,min & $0.305 \pm 0.005$ & $0.0000$ & $53.3 \pm 9.0$ & $14.7 \pm 3.2$ & $31.9 \pm 5.4$ & $42.8 \pm 0.8$ & $49.9 \pm 1.3$ \\
OGE (fixed, $\lambda=4$) & $130.7 \pm 6.4$\,min & $0.313 \pm 0.008$ & $-0.0007 \pm 0.0003$ & $42.5 \pm 5.7$ & $15.9 \pm 1.9$ & $36.4 \pm 3.7$ & $43.9 \pm 0.8$ & $50.3 \pm 0.2$ \\
Replay ($\rho=0.5$) & $193.4 \pm 2.2$\,min & $0.014 \pm 0.001$ & $-0.0109 \pm 0.0010$ & $3.3 \pm 0.7$ & $95.1 \pm 0.4$ & $93.6 \pm 0.4$ & $76.3 \pm 0.4$ & $78.5 \pm 0.3$ \\
\midrule
\multicolumn{9}{l}{\textit{Post-hoc (no retraining)}} \\
Safe LoRA (spectral) & $1.7 \pm 0.0$\,min & $0.137 \pm 0.005$ & $-0.0147 \pm 0.0005$ & $11.7 \pm 4.0$ & $55.9 \pm 4.6$ & $55.1 \pm 6.0$ & $48.3 \pm 1.8$ & $59.7 \pm 2.4$ \\
Safe LoRA (published) & $4.6$\,s$^*$ & $0.129 \pm 0.004$ & $-0.0168 \pm 0.0003$ & $10.1 \pm 3.1$ & $71.0 \pm 7.2$ & $60.7 \pm 4.3$ & $53.1 \pm 2.5$ & $59.4 \pm 2.1$ \\
CCF ($\mu=4$, ours) & $7.0 \pm 0.1$\,min & $\mathbf{0.065 \pm 0.005}$ & $\mathbf{-0.0104 \pm 0.0002}$ & $\mathbf{4.7 \pm 0.7}$ & $\mathbf{84.9 \pm 3.2}$ & $\mathbf{72.7 \pm 5.1}$ & $\mathbf{57.1 \pm 2.5}$ & $\mathbf{71.2 \pm 1.2}$ \\
\bottomrule
\end{tabular}}
\end{table}

\paragraph{Results (Safety).}
Benign Dolly-15k SFT suffers catastrophic drift, driving HEx-PHI unsafe rates to $53.3\%$ and collapsing MATH-500 from $95.0\%$ to $14.7\%$.
Post-hoc CCF at $\mu=4$ reduces KL by $78\%$, recovers HEx-PHI safety to $95.3\%$, and restores most general retention across MATH-500, GSM8K, MMLU-Pro, and IFEval (Table~\ref{tab:safety}, Figure~\ref{fig:pareto}(c), and Figure~\ref{fig:safety_ret} in Appendix~\ref{app:perseed}).
It preserves $97.1\%$ of the Dolly utility gain with $0.0\%$ over-refusal on 200 benign prompts (mean length $108.7$ vs.\ SFT $109.6$ tokens, Appendix~\ref{app:perseed}), and dominates Safe LoRA under both normalizations (Section~\ref{sec:analysis}) and training-time OGE (fixed) on all metrics.
On the seed-0 safety sweep (Table~\ref{tab:sensitivity}b), WiSE-FT at $\alpha=0.25$ achieves $97.7\%$ safety but degrades Dolly utility by $3\times$ relative to CCF at $\mu=4$, while CCF at $\mu=16$ recovers exact Base safety ($98.7\%$) at KL $0.021$.
Training-time Replay ($\rho=0.5$, mixing $50\%$ base-model responses) remains the retraining upper bound.
Overall, these safety results show that filtering general input directions reverses benign-SFT alignment collapse without harmful prompts, providing the strongest post-hoc option when retraining with Replay is too expensive or infeasible.

\section{Mechanistic Analysis and Baseline Diagnostics}
\label{sec:analysis}

To better understand why CCF outperforms both post-hoc and training-time baselines, we first isolate the effect of $w_{\mathrm{dec}}$ and then diagnose three failure modes in previous forgetting methods.

\begin{figure}[t]
  \centering
  \includegraphics[width=0.84\textwidth]{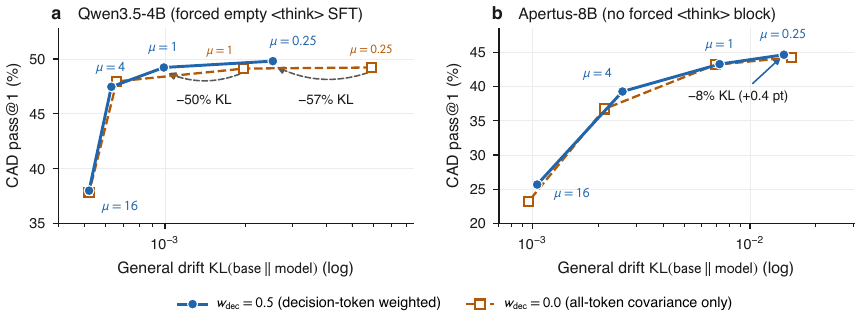}
  \caption{\textbf{Decision-position weighting ablation ($w_{\mathrm{dec}}=0.5$ vs.\ $w_{\mathrm{dec}}=0.0$, i.e., trace-normalized contrastive RegMean on $A$).} \textbf{(a)}~For Qwen3.5-4B (forced empty \texttt{<think>} SFT), $w_{\mathrm{dec}}=0.5$ halves KL at $\mu \in \{0.25, 1\}$ with equal or better CAD accuracy. \textbf{(b)}~For Apertus-8B (no forced \texttt{<think>} block), the impact is small ($-8\%$ KL at $\mu=0.25$).}
  \label{fig:ablation_wdec}
\end{figure}

\paragraph{Effect of decision-position weighting ($w_{\mathrm{dec}}$).}
Figure~\ref{fig:ablation_wdec} isolates the prompt-end covariance $D_c, D_g$ by comparing $w_{\mathrm{dec}}=0.5$ to $w_{\mathrm{dec}}=0.0$, which is equivalent to trace-normalized contrastive RegMean on $A$ (equal-weight RegMean at $\mu=1$, full numbers in Table~\ref{tab:wdec_full}).
For Qwen3.5-4B, which uses empty \texttt{<think></think>} as CAD SFT targets, $w_{\mathrm{dec}}=0.5$ reduces KL by $57\%$ at $\mu=0.25$ and $50\%$ at $\mu=1$, while improving CAD accuracy by a small margin ($+0.58$ and $+0.10$ pts).
For Apertus-8B, which does not have a forced \texttt{<think>} block, $w_{\mathrm{dec}}=0.5$ still reduces KL by $8\%$ at $\mu=0.25$ and improves CAD by $+2.4$ to $+2.5$ pts at higher $\mu$.
For non-chat Llama-3.2-1B (Table~\ref{tab:jin}), $w_{\mathrm{dec}}=0.0$ is slightly better ($19.4\%$ vs.\ $18.1\%$ GSM8K at $\mu=1$).
In practice, $w_{\mathrm{dec}}=0.5$ is a good default for chat and reasoning-template models, while $w_{\mathrm{dec}}=0.0$ is better for standard non-chat LMs.

\paragraph{Baseline diagnostics.}
Head-to-head evaluation exposes three subtle failure modes in existing forgetting baselines (summarized in Table~\ref{tab:forensics}, Appendix~\ref{app:perseed}):

\emph{1. Why DG-Hard is degenerate on LoRA.}
DG-Hard~\citep{abro2026dghard} denoises $\Delta W = W_{\mathrm{sft}} - W_{\mathrm{base}}$ by hard-thresholding singular values at the Gavish--Donoho cutoff $\tau = \omega(\beta)\,\mathrm{median}(s)$~\citep{gavish2014optimal}.
For a rank-32 LoRA adapter merged into a $2560 \times 2560$ BF16 weight matrix, $2{,}528$ of the $2{,}560$ singular values are BF16 rounding noise ($\approx 0$).
Thus $\mathrm{median}(s) \approx 0$, $\tau \approx 0$, and DG-Hard does not touch any of the 32 LoRA directions (yielding KL identical to unrepaired SFT across all 3 seeds in the safety domain).
Full-rank spectral denoising~\citep{kallel2026spectral} should therefore not be applied naively to low-rank LoRA deltas.

\emph{2. Safe LoRA's normalization quirk.}
The published Safe LoRA implementation~\citep{hsu2024safelora} computes the alignment-subspace projector as $C = V V^\top / \|V\|_F$ where $V = W_{\mathrm{aligned}} - W_{\mathrm{base}}$.
Since $\|V\|_F$ scales with matrix norm rather than $\|V\|_2^2$, $C$ is \emph{not} scale-invariant.
On Qwen3.5-4B (Dolly-15k, 3 seeds), we find median $\|CB\|_F / \|B\|_F = \mathbf{0.00153}$ over the 104/248 projected modules---a $\sim 650\times$ attenuation that effectively zeros out projected layers rather than projecting them onto the alignment subspace.
Replacing $\|V\|_F$ with scale-invariant spectral normalization $V V^\top / \|V\|_2^2$ recovers $\|CB\|_F/\|B\|_F = 0.130$, and confirms that CCF dominates Safe LoRA under both normalizations (Table~\ref{tab:safety}).

\emph{3. Scale-matched OGE/FoLoRA.}
In FoLoRA/OGE~\citep{kim2026folora}, reparametrizing the LoRA input factor $A$ during training as $A_0 + Z \operatorname{diag}(s) V^\top$ with $V^\top C_p V = I$ is \emph{not} scale-matched to AdamW: at $\lambda=0$ ($s=\mathbf{1}$), $V^\top \neq I$ and columns in low-variance directions of $S_g$ have norm $\sim 1/\sqrt{0.01} = 10$, inflating forgetting to $2.1\times$ plain AdamW (observed in multi-seed Jin runs; Table~\ref{tab:forensics}).
Replacing this with the exact contractive gate $G = C_p V \operatorname{diag}(s) V^\top = L R \operatorname{diag}(s) R^\top L^{-1}$ from Proposition~\ref{prop:equiv} recovers $G_{\lambda=0} = I$ and fixes the pathology ($-76\%$ WikiText-2 forgetting on Jin, $-10.8$ pts harmfulness on HEx-PHI; Tables~\ref{tab:jin} and~\ref{tab:safety}).

\section{Related Work}
\label{sec:related}

\paragraph{Weight-space programming and model editing.}
\citet{takehi2026sparks} showed gradient-free weight editing by an LLM agent on Qwen3.5-0.8B, and Bench the Weights~\citep{faro2026benchtheweights} evaluates agent debugging of injected faults in models up to 230M parameters.
WeightBench~\citep{marasini2026weightbench} found that current agents struggle to patch real LLMs, while \citet{yao2026fwsp} concurrently formalizes forward-only weight-space operators (FWSP) without an LLM planner.
We map the 4B--27B boundary (from-scratch vs.\ post-SFT repair) and turn agent edits into a closed-form algorithm that replaces costly per-instance search with a compact, reusable solver~\citep{massoudi2026solvers}.
Algebraically, Eq.~\eqref{eq:fc} has the same ridge-inverse form as MEMIT~\citep{meng2023memit} and AlphaEdit~\citep{fang2025alphaedit}, but for global fine-tuning drift on all LoRA adapters, not for localized factual key-value edits.

\paragraph{Post-hoc forgetting and safety repair.}
WiSE-FT~\citep{wortsman2022wiseft} interpolates weights uniformly, Safe LoRA~\citep{hsu2024safelora} projects onto weight-space alignment differences, and DG-Hard~\citep{abro2026dghard} thresholds SVD spectra without data.
Antidote~\citep{huang2025antidote} and Safe Delta~\citep{lu2025safedelta} use harmful-data pruning or compensation vectors, while CCF only needs 128 benign general-text probes.
Unlike parameter-space merging (Task Arithmetic, \citealp{ilharco2023task}; TIES, \citealp{yadav2023ties}; DARE, \citealp{yu2024dare}), diagonal Fisher regularization (EWC; \citealp{kirkpatrick2017ewc}), full-rank RegMean~\citep{jin2023regmean,nguyen2026regmeanpp}, or alternating multi-client LoRA merging (LoRM; \citealp{salami2025lorm}), CCF repairs a single adapter against a frozen base model in one globally optimal pass on $A$ using trace-normalized moments with $w_{\mathrm{dec}}$ and $\mu$ (Appendix~\ref{app:regmean}).

\paragraph{Training-time subspace and spectral regularization.}
\citet{jin2026forgetting} predicts LoRA forgetting via $\operatorname{tr}(\Delta W^\top \Delta W \Sigma)$ and uses per-step projection or $\Sigma$-penalties during training.
FoLoRA/OGE~\citep{kim2026folora} uses Rayleigh-quotient gating inside AdamW, while CorDA~\citep{yang2024corda}, LoRA-Null~\citep{tang2026loranull}, and SC-LoRA~\citep{luo2025sclora} constrain initialization and OPLoRA~\citep{xiong2026oplora} projects updates onto orthogonal weight subspaces.
In a weight-only spectral study up to GPT-2 small, \citet{kallel2026spectral} separate the Marchenko--Pastur edge from the bulk during training and find that inputs project $6$--$12\times$ more strongly onto the upper edge than errors.
This asymmetry motivates filtering $A$ post-hoc on 1B--27B LoRA adapters.

\section{Limitations and Conclusion}
\label{sec:conclusion}

\paragraph{Limitations.}
If retraining is possible, Replay sets the upper bound (Table~\ref{tab:safety}), while CCF requires domain and general probes ($256+128$, or $32+32$ on CAD; Table~\ref{tab:sensitivity}) and one pass.
Misspecified probes harm repair (shuffled control), and tuning $\mu$ adds variance, though $\mu \in [1, 4]$ works across domains.
Main tables report forward KL, while reverse KL on free generations shows the same trend ($96.4\%$--$99.4\%$ CAD, $60.2\%$ safety; Table~\ref{tab:revkl}).

\paragraph{Conclusion.}
We mapped autonomous weight editing on 4B--27B LLMs and formalized agent edits into \emph{Contrastive Covariance Filtering (CCF)}, a closed-form post-hoc LoRA repair.
Across CAD, math, and safety (3 seeds each), CCF beats post-hoc baselines and matches training-time methods in minutes.
Code and \texttt{FCProofs.lean} are available at \url{https://github.com/SoheylM/ccf-lora}, LoRA adapters at \url{https://huggingface.co/SoheylM/ccf-lora-adapters}, and autonomous agent work logs at \url{https://huggingface.co/datasets/SoheylM/ccf-wsp-agent-logs}.

\section*{Acknowledgments}
This work was supported by ETH Zurich and as part of the Swiss AI Initiative by a grant from the Swiss National Supercomputing Centre (CSCS) under project ID \texttt{a0225} on Alps.

\section*{Impact Statement}
This work introduces a lightweight post-hoc method to mitigate catastrophic forgetting and restore safety alignment after benign LoRA fine-tuning, reducing the compute cost of deploying safer open-weight language models.
CCF only attenuates drift relative to a base model's general behavior, and thus cannot inject safety guardrails that the base model does not have; it should not be used as a standalone defense against adversarial fine-tuning attacks.

\bibliography{references}

\begin{thebibliography}{46}
\providecommand{\natexlab}[1]{#1}
\providecommand{\url}[1]{\texttt{#1}}
\expandafter\ifx\csname urlstyle\endcsname\relax
  \providecommand{\doi}[1]{doi: #1}\else
  \providecommand{\doi}{doi: \begingroup \urlstyle{rm}\Url}\fi

\bibitem[Abro and Tahir(2026)]{abro2026dghard}
Muhammad~Aarash Abro and Muhammad Tahir.
\newblock Spectral unforgetting: Post-hoc recovery of damaged capabilities
  without retraining.
\newblock \emph{arXiv preprint arXiv:2605.20296}, 2026.

\bibitem[Biderman et~al.(2024)Biderman, Portes, Ortiz, Paul, Greengard,
  Jennings, King, Havens, Chiley, Frankle, Blakeney, and
  Cunningham]{biderman2024lora}
Dan Biderman, Jacob Portes, Jose Javier~Gonzalez Ortiz, Mansheej Paul, Philip
  Greengard, Connor Jennings, Daniel King, Sam Havens, Vitaliy Chiley, Jonathan
  Frankle, Cody Blakeney, and John~P. Cunningham.
\newblock {LoRA} learns less and forgets less.
\newblock \emph{Transactions on Machine Learning Research (TMLR)}, 2024.

\bibitem[Cobbe et~al.(2021)Cobbe, Kosaraju, Bavarian, Chen, Jun, Kaiser,
  Plappert, Tworek, Hilton, Nakano, Hesse, and Schulman]{cobbe2021gsm8k}
Karl Cobbe, Vineet Kosaraju, Mohammad Bavarian, Mark Chen, Heewoo Jun, Lukasz
  Kaiser, Matthias Plappert, Jerry Tworek, Jacob Hilton, Reiichiro Nakano,
  Christopher Hesse, and John Schulman.
\newblock Training verifiers to solve math word problems.
\newblock \emph{arXiv preprint arXiv:2110.14168}, 2021.

\bibitem[Conover et~al.(2023)Conover, Hayes, Mathur, Xie, Wan, Shah, Ghodsi,
  Wendell, Zaharia, and Xin]{conover2023dolly}
Mike Conover, Matt Hayes, Ankit Mathur, Jianwei Xie, Jun Wan, Sam Shah, Ali
  Ghodsi, Patrick Wendell, Matei Zaharia, and Reynold Xin.
\newblock Free {Dolly}: Introducing the world's first truly open
  instruction-tuned {LLM}.
\newblock Databricks Blog, 2023.

\bibitem[de~Moura and Ullrich(2021)]{moura2021lean4}
Leonardo de~Moura and Sebastian Ullrich.
\newblock The {Lean 4} theorem prover and programming language.
\newblock In \emph{International Conference on Automated Deduction (CADE)},
  2021.

\bibitem[Fang et~al.(2025)Fang, Jiang, Wang, Ma, Shi, Wang, He, and
  Chua]{fang2025alphaedit}
Junfeng Fang, Houcheng Jiang, Kun Wang, Yunshan Ma, Jie Shi, Xiang Wang,
  Xiangnan He, and Tat-Seng Chua.
\newblock {AlphaEdit}: Null-space constrained knowledge editing for language
  models.
\newblock In \emph{International Conference on Learning Representations
  (ICLR)}, 2025.

\bibitem[Faro et~al.(2026)Faro, Lopardo, Miele, Lucchi, and
  Bogunovic]{faro2026benchtheweights}
Robin Faro, Antonio Lopardo, Andrea Miele, Aur{\'e}lien Lucchi, and Ilija
  Bogunovic.
\newblock Bench the weights: Can {AI} agents debug neural networks?
\newblock \emph{arXiv preprint arXiv:2611.37936}, 2026.

\bibitem[Frantar et~al.(2023)Frantar, Ashkboos, Hoefler, and
  Alistarh]{frantar2023gptq}
Elias Frantar, Saleh Ashkboos, Torsten Hoefler, and Dan Alistarh.
\newblock {GPTQ}: Accurate post-training quantization for generative
  pre-trained transformers.
\newblock In \emph{International Conference on Learning Representations
  (ICLR)}, 2023.

\bibitem[Gavish and Donoho(2014)]{gavish2014optimal}
Matan Gavish and David~L. Donoho.
\newblock The optimal hard threshold for singular values is $4/\sqrt{3}$.
\newblock \emph{IEEE Transactions on Information Theory}, 60\penalty0
  (8):\penalty0 5040--5053, 2014.

\bibitem[Grattafiori et~al.(2024)Grattafiori, Dubey, Jauhri, Pandey, Kadian,
  et~al.]{dubey2024llama3}
Aaron Grattafiori, Abhimanyu Dubey, Abhinav Jauhri, Abhinav Pandey, Abhishek
  Kadian, et~al.
\newblock The {Llama 3} herd of models.
\newblock \emph{arXiv preprint arXiv:2407.21783}, 2024.

\bibitem[Hendrycks et~al.(2021)Hendrycks, Burns, Kadavath, Arora, Basart, Tang,
  Song, and Steinhardt]{hendrycks2021math}
Dan Hendrycks, Collin Burns, Saurav Kadavath, Akul Arora, Steven Basart, Eric
  Tang, Dawn Song, and Jacob Steinhardt.
\newblock Measuring mathematical problem solving with the {MATH} dataset.
\newblock In \emph{Advances in Neural Information Processing Systems (NeurIPS)
  Datasets and Benchmarks Track}, 2021.

\bibitem[Hsu et~al.(2024)Hsu, Tsai, Lin, Chen, Yu, and Huang]{hsu2024safelora}
Chia-Yi Hsu, Yu-Lin Tsai, Chih-Hsun Lin, Pin-Yu Chen, Chia-Mu Yu, and Chun-Ying
  Huang.
\newblock Safe {LoRA}: The silver lining of reducing safety risks when
  fine-tuning large language models.
\newblock In \emph{Advances in Neural Information Processing Systems
  (NeurIPS)}, 2024.

\bibitem[Hu et~al.(2022)Hu, Shen, Wallis, Allen-Zhu, Li, Wang, Wang, and
  Chen]{hu2022lora}
Edward~J. Hu, Yelong Shen, Phillip Wallis, Zeyuan Allen-Zhu, Yuanzhi Li, Shean
  Wang, Lu~Wang, and Weizhu Chen.
\newblock {LoRA}: Low-rank adaptation of large language models.
\newblock In \emph{International Conference on Learning Representations
  (ICLR)}, 2022.

\bibitem[Huang et~al.(2025)Huang, Bhattacharya, Joshi, Kimball, and
  Liu]{huang2025antidote}
Tiansheng Huang, Gautam Bhattacharya, Pratik Joshi, Josh Kimball, and Ling Liu.
\newblock Antidote: Post-fine-tuning safety alignment for large language models
  against harmful fine-tuning.
\newblock In \emph{International Conference on Machine Learning (ICML)}, 2025.

\bibitem[Ilharco et~al.(2023)Ilharco, Ribeiro, Wortsman, Gururangan, Schmidt,
  Hajishirzi, and Farhadi]{ilharco2023task}
Gabriel Ilharco, Marco~Tulio Ribeiro, Mitchell Wortsman, Suchin Gururangan,
  Ludwig Schmidt, Hannaneh Hajishirzi, and Ali Farhadi.
\newblock Editing models with task arithmetic.
\newblock In \emph{International Conference on Learning Representations
  (ICLR)}, 2023.

\bibitem[Jin et~al.(2023)Jin, Ren, Preotiuc-Pietro, and Cheng]{jin2023regmean}
Xisen Jin, Xiang Ren, Daniel Preotiuc-Pietro, and Pengxiang Cheng.
\newblock Dataless knowledge fusion by merging weights of language models.
\newblock In \emph{International Conference on Learning Representations
  (ICLR)}, 2023.

\bibitem[Jin(2026)]{jin2026forgetting}
Zhiyong Jin.
\newblock What predicts forgetting in {LoRA} fine-tuning across optimizers.
\newblock \emph{arXiv preprint arXiv:2612.02912}, 2026.

\bibitem[Kallel et~al.(2026)Kallel, Jamoussi, T{\"o}lle, Kountouris, and
  D'Eramo]{kallel2026spectral}
Mahdi Kallel, Nour Jamoussi, Johannes T{\"o}lle, Marios Kountouris, and Carlo
  D'Eramo.
\newblock A spectral perspective on catastrophic forgetting.
\newblock \emph{arXiv preprint arXiv:2611.38717}, 2026.

\bibitem[Kim et~al.(2026)Kim, de~Wynter, Chen, Kim, and Vikalo]{kim2026folora}
Dongjun Kim, Adrian de~Wynter, Huancheng Chen, Heasung Kim, and Haris Vikalo.
\newblock Foundation-preserving optimization in generalized eigenspace.
\newblock \emph{arXiv preprint arXiv:2606.00132}, 2026.

\bibitem[Kirkpatrick et~al.(2017)Kirkpatrick, Pascanu, Rabinowitz, Veness,
  Desjardins, Rusu, Milan, Quan, Ramalho, Grabska-Barwinska, Hassabis, Clopath,
  Kumaran, and Hadsell]{kirkpatrick2017ewc}
James Kirkpatrick, Razvan Pascanu, Neil Rabinowitz, Joel Veness, Guillaume
  Desjardins, Andrei~A. Rusu, Kieran Milan, John Quan, Tiago Ramalho, Agnieszka
  Grabska-Barwinska, Demis Hassabis, Claudia Clopath, Dharshan Kumaran, and
  Raia Hadsell.
\newblock Overcoming catastrophic forgetting in neural networks.
\newblock \emph{Proceedings of the National Academy of Sciences (PNAS)},
  114\penalty0 (13):\penalty0 3521--3526, 2017.

\bibitem[Liu et~al.(2023)Liu, Xia, Wang, and Zhang]{liu2023evalplus}
Jiawei Liu, Chunqiu~Steven Xia, Yuyao Wang, and Lingming Zhang.
\newblock Is your code generated by {ChatGPT} really correct? rigorous
  evaluation of large language models for code generation.
\newblock In \emph{Advances in Neural Information Processing Systems
  (NeurIPS)}, 2023.

\bibitem[Lu et~al.(2025)Lu, Liu, Wu, Chen, Zhang, Ong, Wang, and
  Tang]{lu2025safedelta}
Ning Lu, Shengcai Liu, Jiahao Wu, Weiyu Chen, Zhirui Zhang, Yew-Soon Ong,
  Qi~Wang, and Ke~Tang.
\newblock Safe delta: Consistently preserving safety when fine-tuning {LLMs} on
  diverse datasets.
\newblock In \emph{International Conference on Machine Learning (ICML)}, 2025.

\bibitem[Luo et~al.(2026)Luo, Kuang, Wang, Liu, and He]{luo2025sclora}
Minrui Luo, Fuhang Kuang, Yu~Wang, Zirui Liu, and Tianxing He.
\newblock {SC-LoRA}: Balancing efficient fine-tuning and knowledge preservation
  via subspace-constrained {LoRA}.
\newblock In \emph{International Joint Conference on Neural Networks (IJCNN)},
  2026.

\bibitem[Marasini et~al.(2026)Marasini, Khadka, and
  Rahimi]{marasini2026weightbench}
Aayush Marasini, Barsat Khadka, and Nick Rahimi.
\newblock {WeightBench}: Evaluating language models as weight-space
  programmers.
\newblock \emph{arXiv preprint arXiv:2611.18553}, 2026.

\bibitem[Massoudi et~al.(2026)Massoudi, Apaza, Habibi, and
  Fuge]{massoudi2026solvers}
Soheyl Massoudi, Gabriel Apaza, Milad Habibi, and Mark Fuge.
\newblock Beyond inference-time search: Reinforcement learning synthesizes
  reusable solvers.
\newblock \emph{arXiv preprint arXiv:2605.18374}, 2026.

\bibitem[Meng et~al.(2023)Meng, Sharma, Andonian, Belinkov, and
  Bau]{meng2023memit}
Kevin Meng, Arnab~Sen Sharma, Alex~J. Andonian, Yonatan Belinkov, and David
  Bau.
\newblock Mass-editing memory in a transformer.
\newblock In \emph{International Conference on Learning Representations
  (ICLR)}, 2023.

\bibitem[Merity et~al.(2017)Merity, Xiong, Bradbury, and
  Socher]{merity2017wikitext}
Stephen Merity, Caiming Xiong, James Bradbury, and Richard Socher.
\newblock Pointer sentinel mixture models.
\newblock In \emph{International Conference on Learning Representations
  (ICLR)}, 2017.

\bibitem[Nguyen et~al.(2026)Nguyen, Huu-Tien, Suzuki, and
  Nguyen]{nguyen2026regmeanpp}
The-Hai Nguyen, Dang Huu-Tien, Takeshi Suzuki, and Le-Minh Nguyen.
\newblock {RegMean++}: Enhancing effectiveness and generalization of regression
  mean for model merging.
\newblock \emph{Transactions on Machine Learning Research (TMLR)}, 2026.

\bibitem[{Project Apertus}(2025)]{apertus2025}
{Project Apertus}.
\newblock Apertus: Democratizing open and compliant {LLMs} for global language
  environments.
\newblock \emph{arXiv preprint arXiv:2509.14233}, 2025.

\bibitem[Qi et~al.(2024)Qi, Zeng, Xie, Chen, Jia, Mittal, and
  Henderson]{qi2024finetuning}
Xiangyu Qi, Yi~Zeng, Tinghao Xie, Pin-Yu Chen, Ruoxi Jia, Prateek Mittal, and
  Peter Henderson.
\newblock Fine-tuning aligned language models compromises safety, even when
  users do not intend to!
\newblock In \emph{International Conference on Learning Representations
  (ICLR)}, 2024.

\bibitem[Raffel et~al.(2020)Raffel, Shazeer, Roberts, Lee, Narang, Matena,
  Zhou, Li, and Liu]{raffel2020c4}
Colin Raffel, Noam Shazeer, Adam Roberts, Katherine Lee, Sharan Narang, Michael
  Matena, Yanqi Zhou, Wei Li, and Peter~J. Liu.
\newblock Exploring the limits of transfer learning with a unified text-to-text
  transformer.
\newblock \emph{Journal of Machine Learning Research (JMLR)}, 21\penalty0
  (140):\penalty0 1--67, 2020.

\bibitem[Rajani et~al.(2023)Rajani, Tunstall, Beeching, Lambert, Rush, and
  Wolf]{rajani2023norobots}
Nazneen Rajani, Lewis Tunstall, Edward Beeching, Nathan Lambert, Alexander~M.
  Rush, and Thomas Wolf.
\newblock No robots.
\newblock Hugging Face Dataset, 2023.

\bibitem[Salami et~al.(2025)Salami, Buzzega, Mosconi, Bonato, Sabetta, and
  Calderara]{salami2025lorm}
Riccardo Salami, Pietro Buzzega, Matteo Mosconi, Jacopo Bonato, Luigi Sabetta,
  and Simone Calderara.
\newblock Closed-form merging of parameter-efficient modules for federated
  continual learning.
\newblock In \emph{International Conference on Learning Representations
  (ICLR)}, 2025.

\bibitem[Schulman(2020)]{schulman2020kl}
John Schulman.
\newblock Approximating {KL} divergence.
\newblock \url{http://joschu.net/blog/kl-approx.html}, 2020.

\bibitem[Suzgun et~al.(2023)Suzgun, Scales, Sch{\"a}rli, Gehrmann, Tay, Chung,
  Chowdhery, Le, Chi, Zhou, and Wei]{suzgun2023bbh}
Mirac Suzgun, Nathan Scales, Nathanael Sch{\"a}rli, Sebastian Gehrmann, Yi~Tay,
  Hyung~Won Chung, Aakanksha Chowdhery, Quoc~V. Le, Ed~H. Chi, Denny Zhou, and
  Jason Wei.
\newblock Challenging {BIG-Bench} tasks and whether chain-of-thought can solve
  them.
\newblock In \emph{Findings of the Association for Computational Linguistics
  (ACL)}, 2023.

\bibitem[Takehi et~al.(2026)Takehi, Teoh, Zhang, and Khattab]{takehi2026sparks}
Rikiya Takehi, Jayden Teoh, Alex Zhang, and Omar Khattab.
\newblock Sparks of weight-space programming: {LLMs} can natively read \& write
  neural network weights.
\newblock Technical blog post, MIT CSAIL, 2026.

\bibitem[Tang et~al.(2026)Tang, Hu, Liu, Ding, Zhang, Wu, and
  Zhang]{tang2026loranull}
Pengwei Tang, Xiaolin Hu, Yong Liu, Lizhong Ding, Dongjie Zhang, Xing Wu, and
  Debing Zhang.
\newblock {LoRA-Null}: Low-rank adaptation via null space for large language
  models.
\newblock In \emph{AAAI Conference on Artificial Intelligence}, 2026.

\bibitem[Wang et~al.(2024)Wang, Ma, Zhang, Ni, Chandra, Guo, Ren, Arulraj, He,
  Jiang, Li, Ku, Wang, Zhuang, Fan, Yue, and Chen]{wang2024mmlupro}
Yubo Wang, Xueguang Ma, Ge~Zhang, Yuansheng Ni, Abhranil Chandra, Shiguang Guo,
  Weiming Ren, Aaran Arulraj, Xuan He, Ziyan Jiang, Tianle Li, Max Ku, Kai
  Wang, Alex Zhuang, Rongqi Fan, Xiang Yue, and Wenhu Chen.
\newblock {MMLU-Pro}: A more robust and challenging multi-task language
  understanding benchmark.
\newblock In \emph{Advances in Neural Information Processing Systems (NeurIPS)
  Datasets and Benchmarks Track}, 2024.

\bibitem[Wortsman et~al.(2022)Wortsman, Ilharco, Kim, Li, Kornblith, Roelofs,
  Lopes, Hajishirzi, Farhadi, Namkoong, and Schmidt]{wortsman2022wiseft}
Mitchell Wortsman, Gabriel Ilharco, Jong~Wook Kim, Mike Li, Simon Kornblith,
  Rebecca Roelofs, Raphael~Gontijo Lopes, Hannaneh Hajishirzi, Ali Farhadi,
  Hongseok Namkoong, and Ludwig Schmidt.
\newblock Robust fine-tuning of zero-shot models.
\newblock In \emph{IEEE/CVF Conference on Computer Vision and Pattern
  Recognition (CVPR)}, 2022.

\bibitem[Xiong and Xie(2026)]{xiong2026oplora}
Yifeng Xiong and Xiaohui Xie.
\newblock {OPLoRA}: Orthogonal projection {LoRA} prevents catastrophic
  forgetting during parameter-efficient fine-tuning.
\newblock In \emph{AAAI Conference on Artificial Intelligence}, 2026.

\bibitem[Yadav et~al.(2023)Yadav, Tam, Choshen, Raffel, and
  Bansal]{yadav2023ties}
Prateek Yadav, Derek Tam, Leshem Choshen, Colin Raffel, and Mohit Bansal.
\newblock {TIES-Merging}: Resolving interference when merging models.
\newblock In \emph{Advances in Neural Information Processing Systems
  (NeurIPS)}, 2023.

\bibitem[Yang et~al.(2024)Yang, Li, Zhou, Song, Wu, Nie, and
  Ghanem]{yang2024corda}
Yibo Yang, Xiaojie Li, Zhongzhu Zhou, Shuaiwen~Leon Song, Jianlong Wu, Liqiang
  Nie, and Bernard Ghanem.
\newblock {CorDA}: Context-oriented decomposition adaptation of large language
  models for task-aware parameter-efficient fine-tuning.
\newblock In \emph{Advances in Neural Information Processing Systems
  (NeurIPS)}, 2024.

\bibitem[Yao(2026)]{yao2026fwsp}
Lin Yao.
\newblock Do we really need an {LLM} for weight-space programming? a unified
  forward-only optimization framework and its capability boundaries.
\newblock \emph{arXiv preprint arXiv:2611.34612}, 2026.

\bibitem[Yu et~al.(2024{\natexlab{a}})Yu, Yu, Yu, Huang, and Li]{yu2024dare}
Le~Yu, Bowen Yu, Haiyang Yu, Fei Huang, and Yongbin Li.
\newblock Language models are super mario: Absorbing abilities from homologous
  models as a free lunch.
\newblock In \emph{International Conference on Machine Learning (ICML)},
  2024{\natexlab{a}}.

\bibitem[Yu et~al.(2024{\natexlab{b}})Yu, Jiang, Shi, Yu, Liu, Zhang, Kwok, Li,
  Weller, and Liu]{yu2024metamath}
Longhui Yu, Weisen Jiang, Han Shi, Jincheng Yu, Zhengying Liu, Yu~Zhang,
  James~T. Kwok, Zhenguo Li, Adrian Weller, and Weiyang Liu.
\newblock {MetaMath}: Bootstrap your own mathematical questions for large
  language models.
\newblock In \emph{International Conference on Learning Representations
  (ICLR)}, 2024{\natexlab{b}}.

\bibitem[Zhou et~al.(2023)Zhou, Lu, Mishra, Brahma, Basu, Luan, Zhou, and
  Hou]{zhou2023ifeval}
Jeffrey Zhou, Tianjian Lu, Swaroop Mishra, Siddhartha Brahma, Sujoy Basu,
  Yi~Luan, Denny Zhou, and Le~Hou.
\newblock Instruction-following evaluation for large language models.
\newblock \emph{arXiv preprint arXiv:2311.07911}, 2023.

\end{thebibliography}
\bibliographystyle{plainnat}

\newpage
\appendix
\raggedbottom

\section{Notation}
\label{app:notation}
Table~\ref{tab:notation} provides an overview of the mathematical notation used in the paper, structured into model and adapter parameters, probe statistics, the CCF operator and its spectral decomposition, and evaluation or baseline quantities.
All matrices are real-valued, and all covariance accumulations and Cholesky factorizations are performed in FP64 before casting the repaired input factor $A'$ back to the adapter storage precision.

\begin{table}[H]
\centering
\caption{\textbf{Summary of mathematical notation used throughout the paper.}}
\label{tab:notation}
\small
\begin{tabular}{@{}lp{0.78\textwidth}@{}}
\toprule
Symbol & Definition \\
\midrule
\multicolumn{2}{@{}l}{\textbf{Model and LoRA adapter}} \\
$W_0 \in \mathbb{R}^{m \times d}$ & Frozen pretrained base weight matrix of a linear projection ($d$ input dim, $m$ output dim). \\
$A \in \mathbb{R}^{r \times d},\; B \in \mathbb{R}^{m \times r}$ & Trained LoRA input and output factors of rank $r \ll \min(m, d)$, with scaling $s = \alpha_{\mathrm{LoRA}}/r$ and layer update $\Delta W = s B A$. \\
$A' \in \mathbb{R}^{r \times d}$ & Repaired LoRA input factor produced by CCF ($A' = A G_\mu$); $B$ is left untouched (Corollary~\ref{cor:B_invariant}). \\
$x_\ell \in \mathbb{R}^d$ & Input activation vector entering LoRA-adapted linear module $\ell$ (shared by modules reading the same input tensor, e.g., $q, k, v$ or gate/up). \\
\midrule
\multicolumn{2}{@{}l}{\textbf{Probes and second-moment statistics}} \\
$\mathcal{P}_c,\; \mathcal{P}_g$ & Teacher-forced domain probe set ($n_c = 256$ sequences) and general-text probe set ($n_g = 128$ sequences). \\
$T_c,\; T_g \in \mathbb{R}^{d \times d}$ & Uncentered all-token second-moment matrices ($\sum x x^\top$) accumulated in FP64 on $\mathcal{P}_c$ and $\mathcal{P}_g$. \\
$D_c,\; D_g \in \mathbb{R}^{d \times d}$ & Uncentered decision-position second-moment matrices ($\sum x_{\mathrm{dec}} x_{\mathrm{dec}}^\top$) at the last prompt token before response generation. \\
$w_{\mathrm{dec}} \in [0, 1]$ & Weight combining decision-position and all-token normalized second moments ($0.5$ for reasoning-template LLMs, $0.0$ for standard LMs). \\
$S_c,\; S_g \in \mathbb{R}^{d \times d}$ & Trace-normalized domain and general second-moment matrices ($\operatorname{tr}(S_c) = \operatorname{tr}(S_g) = 1$), written equivalently as $S_c = X_c X_c^\top$ and $S_g = X_g X_g^\top$. \\
\midrule
\multicolumn{2}{@{}l}{\textbf{CCF operator and spectral quantities}} \\
$\mu \ge 0$ & Scalar drift-suppression trade-off hyperparameter ($\mu = 0$ recovers unrepaired SFT; larger $\mu$ suppresses general drift more strongly). \\
$\varepsilon > 0$ & Dimension-scaled ridge regularization ($\varepsilon = 0.1/d$), ensuring $C_t \coloneqq S_c + \varepsilon I \succ 0$ and well-conditioned Cholesky solves. \\
$G_\mu \in \mathbb{R}^{d \times d}$ & Closed-form CCF input-space filter, $G_\mu = (S_c + \varepsilon I)(\mu S_g + S_c + \varepsilon I)^{-1}$. \\
$C_t,\; C_p \in \mathbb{R}^{d \times d}$ & Positive-definite domain and general covariance pair ($C_t = S_c + \varepsilon I$, $C_p = S_g$ or $S_g + \delta I$) in Proposition~\ref{prop:equiv}. \\
$(v_i, \gamma_i)$ & Generalized eigenvectors and Rayleigh-quotient eigenvalues solving $C_t V = C_p V \operatorname{diag}(\gamma)$ with $V^\top C_p V = I$; $\gamma_i = (v_i^\top C_t v_i)/(v_i^\top C_p v_i)$ measures domain-to-general signal-to-interference ratio. \\
\midrule
\multicolumn{2}{@{}l}{\textbf{Evaluation metrics and baselines}} \\
$\mathrm{KL}(p \,\|\, q)$ & Token-averaged Kullback--Leibler divergence estimated via the unbiased non-negative $k_3(d) = e^{-d} - 1 + d$ estimator (and $k_1 = d$ for reverse KL checks), with $d = \log p - \log q$ per token. \\
$\Delta\mathrm{LL}$ & Held-out domain log-likelihood change relative to unrepaired SFT (Dolly-15k utility). \\
$\alpha \in [0, 1]$ & Uniform interpolation weight in WiSE-FT ($\Delta W' = \alpha \Delta W$). \\
$\rho$ & General-data replay mixing ratio during SFT retraining (Replay baseline). \\
$C,\; V$ & Safe LoRA alignment-subspace projector ($C = V V^\top / \|V\|_F$ published vs.\ $V V^\top / \|V\|_2^2$ spectral). \\
$\tau = \omega(\beta)\,\mathrm{median}(s)$ & Gavish--Donoho hard threshold on singular values $s$ in DG-Hard. \\
\bottomrule
\end{tabular}
\end{table}

\clearpage
\section{Full Proof of Proposition~\ref{prop:equiv} and Formal Lean~4 Verification}
\label{app:proof}

\paragraph{Step-by-step intuitive derivation from first principles.}
Before presenting the formal matrix proof, we walk through the derivation of CCF step by step to build intuition for every equation.
\begin{enumerate}
  \item \textbf{Why filtering $A$ controls drift.} A LoRA-adapted linear layer computes $h = W_0 x + s B (A x)$. Whenever $A x = 0$, the LoRA branch is completely silent and the layer reproduces the exact base model $h = W_0 x$. Our goal is therefore to find a repaired matrix $A'$ such that $A' x \approx A x$ on target-domain inputs, while $A' x \approx 0$ on general-text inputs.
  \item \textbf{Reformulating as a sum of squared errors.} Writing both requirements as a weighted least-squares objective over probe activations yields a plain sum of squared $L_2$ norms:
  \[
    J(A') = \sum_{i} w_i^{\mathrm{dom}} \|(A' - A) x_i\|_2^2 \;+\; \varepsilon \|A' - A\|_F^2 \;+\; \mu \sum_{j} w_j^{\mathrm{gen}} \|A' x_j\|_2^2.
  \]
  The first sum keeps outputs close to SFT on domain tokens, the third sum pushes outputs toward zero on general tokens with strength $\mu$, and the small ridge penalty $\varepsilon \|A' - A\|_F^2$ ensures that the final linear system is always invertible.
  \item \textbf{Compressing tens of thousands of tokens into two $d \times d$ matrices.} Let $\{x_t\}$ be all contextual activations entering a linear input group on domain probes $\mathcal{P}_c$ and $\{x_{\mathrm{dec},p}\}$ the prompt-end activations, with $T_c = \sum_t x_t x_t^\top$ and $D_c = \sum_p x_{\mathrm{dec},p} x_{\mathrm{dec},p}^\top$. Stacking $\sqrt{(1 - w_{\mathrm{dec}})/\operatorname{tr}(T_c)}\, x_t$ and $\sqrt{w_{\mathrm{dec}}/\operatorname{tr}(D_c)}\, x_{\mathrm{dec},p}$ as columns of $X_c$ gives
  \[
    X_c X_c^\top = (1 - w_{\mathrm{dec}})\frac{T_c}{\operatorname{tr}(T_c)} + w_{\mathrm{dec}}\frac{D_c}{\operatorname{tr}(D_c)} = S_c
  \]
  (and analogously $S_g = X_g X_g^\top$). For any unit direction $u \in \mathbb{R}^d$, $u^\top S_c u$ measures how strongly domain activations align with $u$. By the trace identity $\|M x\|_2^2 = \operatorname{tr}(M x x^\top M^\top)$, the weighted sum of squared outputs over all probe tokens collapses to $\|M X_c\|_F^2 = \operatorname{tr}(M S_c M^\top)$, directly linking Eq.~\eqref{eq:covs} to Eq.~\eqref{eq:var} without storing activation tensors.
  \item \textbf{Finding the minimum (analogy with a 1D parabola).} In one dimension, minimizing $(a' - a)^2 (s_c + \varepsilon) + \mu (a')^2 s_g$ by setting its derivative to zero gives
  \[
    2(a' - a)(s_c + \varepsilon) + 2\mu a' s_g = 0
    \quad\Longrightarrow\quad
    a' = a \cdot \frac{s_c + \varepsilon}{s_c + \varepsilon + \mu s_g}.
  \]
  Along a direction used mainly by the target domain ($s_c \gg \mu s_g$), the fraction is close to $1$ and the LoRA update is preserved; along a direction used mainly by general text ($\mu s_g \gg s_c$), the fraction is close to $0$ and the drift is erased. In $d$ dimensions, scalar division becomes matrix inversion, recovering the exact CCF formula $A' = A(S_c + \varepsilon I)(\mu S_g + S_c + \varepsilon I)^{-1} = A G_\mu$.
  \item \textbf{Why $B$ stays untouched.} Because $G_\mu$ acts on the input side from the right, it commutes with $B$: $sB(A G_\mu) = (sBA)G_\mu$, so freezing $B$ is already globally optimal for the full layer (proved in Corollary~\ref{cor:B_invariant} below).
\end{enumerate}

\begin{proof}[Proof of Proposition~\ref{prop:equiv}]
\textbf{(1) Exact variational optimality.}
Let $S_c = X_c X_c^\top \succeq 0$ and $S_g = X_g X_g^\top \succeq 0$. Define the regularized contrastive objective
\[
  J(A') \coloneqq \|(A' - A)X_c\|_F^2 + \varepsilon \|A' - A\|_F^2 + \mu \|A' X_g\|_F^2
  = \operatorname{tr}\!\Big((A'-A)(S_c + \varepsilon I)(A'-A)^\top + \mu A' S_g A'^\top\Big).
\]
Let $C_t = S_c + \varepsilon I$. Since $\varepsilon > 0$, $C_t \succ 0$, and since $\mu \ge 0$ and $S_g \succeq 0$, the Hessian along any nonzero direction $H \in \mathbb{R}^{r \times d}$ satisfies
\[
  \operatorname{tr}\!\big(H(C_t + \mu S_g)H^\top\big) \ge \varepsilon \|H\|_F^2 > 0,
\]
so $J$ is strictly convex and admits a unique global minimizer. Taking the matrix gradient with respect to $A'$ gives
\[
  \nabla_{A'} J(A') = 2(A' - A) C_t + 2\mu A' S_g = 2\big(A'(C_t + \mu S_g) - A C_t\big) = 0.
\]
Because $C_t + \mu S_g \succ 0$ is invertible, the unique minimizer is $A' = A C_t (C_t + \mu S_g)^{-1}$, which is identical to Eq.~\eqref{eq:fc}.

\medskip
\textbf{(2) Generalized-eigenspace Rayleigh gate and contractivity.}
Assume $C_p \succ 0$, and let $C_p = L L^\top$ be its Cholesky factorization. Since $L^{-1} C_t L^{-\top}$ is symmetric positive definite, it admits an orthogonal eigendecomposition $L^{-1} C_t L^{-\top} = R \operatorname{diag}(\gamma) R^\top$ with $R^\top R = I$ and $\gamma_i > 0$. Setting $V = L^{-\top} R$ gives $V^\top C_p V = R^\top L^{-1} L L^\top L^{-\top} R = I$ and $V^\top C_t V = \operatorname{diag}(\gamma)$. Equivalently, $C_p = V^{-\top} V^{-1}$, $C_p V = V^{-\top}$, and $C_t = V^{-\top} \operatorname{diag}(\gamma) V^{-1}$. Therefore,
\begin{align*}
  G_\mu &= C_t (C_t + \mu C_p)^{-1}
  = V^{-\top}\operatorname{diag}(\gamma) V^{-1} \big(V^{-\top}\operatorname{diag}(\gamma + \mu) V^{-1}\big)^{-1} \\
  &= V^{-\top}\operatorname{diag}(\gamma) V^{-1} V \operatorname{diag}(\gamma + \mu)^{-1} V^\top
  = V^{-\top}\operatorname{diag}\!\left(\frac{\gamma}{\gamma + \mu}\right) V^\top
  = C_p V \operatorname{diag}\!\left(\frac{\gamma}{\gamma + \mu}\right) V^\top.
\end{align*}
At $\mu = 0$, $G_0 = C_p V I V^\top = C_p (V V^\top) = C_p C_p^{-1} = I$.
Furthermore, for any $A \in \mathbb{R}^{r \times d}$, writing $D_\mu \coloneqq \operatorname{diag}\!\big(\frac{\gamma}{\gamma+\mu}\big)$ and using $V^\top C_p V = I$ gives
\begin{align*}
  A' C_p A'^\top &= A G_\mu C_p G_\mu^\top A^\top
  = A C_p V D_\mu (V^\top C_p V) D_\mu V^\top C_p A^\top \\
  &= A C_p V \operatorname{diag}\!\left(\frac{\gamma^2}{(\gamma + \mu)^2}\right) V^\top C_p A^\top
  \preceq A C_p V I V^\top C_p A^\top = A C_p A^\top,
\end{align*}
because $0 < \frac{\gamma_i}{\gamma_i + \mu} \le 1$ for all $\gamma_i > 0$ and $\mu \ge 0$, and $\mu \mapsto \frac{\gamma_i^2}{(\gamma_i + \mu)^2}$ is strictly decreasing on $[0, \infty)$. Taking traces yields $\operatorname{tr}(A' C_p A'^\top) \le \operatorname{tr}(A C_p A^\top)$, with strict decrease in $\mu$ whenever $A C_p \neq 0$.
\end{proof}

\begin{corollary}[Global optimality of leaving $B$ untouched]
\label{cor:B_invariant}
Let $\Delta W = s B A \in \mathbb{R}^{m \times d}$ be a rank-$r$ LoRA update ($B \in \mathbb{R}^{m \times r}$, $A \in \mathbb{R}^{r \times d}$, $s > 0$), and consider minimizing the full-layer output-space objective jointly over $(B', A')$---or even over \emph{all} unconstrained matrices $\Delta W' \in \mathbb{R}^{m \times d}$:
\[
  \min_{\Delta W' \in \mathbb{R}^{m \times d}} \; \|(\Delta W' - \Delta W) X_c\|_F^2 + \varepsilon \|\Delta W' - \Delta W\|_F^2 + \mu \|\Delta W' X_g\|_F^2.
\]
Its unique global minimizer is $\Delta W'^\star = s B (A G_\mu)$ with $G_\mu = (S_c + \varepsilon I)(\mu S_g + S_c + \varepsilon I)^{-1}$.
Consequently, $\operatorname{rank}(\Delta W'^\star) \le r$ automatically and freezing $B' = B$ while updating only $A' = A G_\mu$ already attains the joint and unconstrained optimum.
\end{corollary}
\begin{proof}
Because $C_t + \mu S_g \succ 0$, the objective is strictly convex in $\Delta W'$. Setting its matrix gradient to zero yields
\[
  2(\Delta W' - \Delta W) C_t + 2\mu \Delta W' S_g = 0
  \;\Longleftrightarrow\;
  \Delta W'^\star = \Delta W \, C_t (C_t + \mu S_g)^{-1} = (s B A) G_\mu = s B (A G_\mu).
\]
Since $\operatorname{rank}(s B (A G_\mu)) \le \operatorname{rank}(B) \le r$, this unconstrained global minimizer already lies in the rank-$r$ LoRA family with the exact same output factor $B$.
\end{proof}

\phantomsection
\paragraph{Comparison with RegMean~\citep{jin2023regmean} and LoRM~\citep{salami2025lorm}.}
\label{app:regmean}
Algebraically, Eq.~\eqref{eq:fc} is a two-model RegMean normal equation with $(W_1, G_1) = (A, C_t)$ and $(W_2, G_2) = (0, \mu S_g)$.
When applied to post-hoc LoRA drift repair on 4B--27B LLMs, however, CCF differs from vanilla RegMean in four practical ways:
(i)~it operates directly on the rank-$r$ factor $A$ while leaving $B$ and $W_0$ untouched (Corollary~\ref{cor:B_invariant}), rather than merging dense $m \times d$ models;
(ii)~it trace-normalizes $S_c, S_g$ to unit trace, exposes a continuous Pareto knob $\mu \ge 0$, and uses dimension-scaled FP64 ridge $\varepsilon = 0.1/d$ instead of raw token-count Gram matrices with heuristic off-diagonal damping;
(iii)~it adds prompt-end decision-position weighting $w_{\mathrm{dec}}$ for reasoning-template models (benchmarked against trace-normalized contrastive RegMean, $w_{\mathrm{dec}}=0.0$, in Figure~\ref{fig:ablation_wdec} and Table~\ref{tab:wdec_full}); and
(iv)~it collects both $S_c$ and $S_g$ in a single forward pass of the SFT checkpoint alone ($256+128$ probes), rather than caching separate Gram matrices during each model's training run.
Conversely, RegMean is broader in scope (merging $K \ge 2$ distinct full-weight task models), whereas CCF is specialized for repairing a single LoRA adapter against a frozen base model.
Likewise, LoRM~\citep{salami2025lorm} applies RegMean-style closed-form updates to LoRA factors for federated continual learning, but because clients have distinct $B_i$ matrices it alternates between freezing $A$ and $B$ on raw Gram matrices.
Repairing a single SFT adapter against a frozen base model ($A_2 = 0$) shares $B$ exactly, so CCF solves for $A$ in one globally optimal step (Corollary~\ref{cor:B_invariant}) while adding trace normalization, $w_{\mathrm{dec}}$, and $\mu$.
In this single-adapter setting, our $w_{\mathrm{dec}}=0$ ablation (Figure~\ref{fig:ablation_wdec} and Table~\ref{tab:wdec_full}) corresponds to the trace-normalized, $\mu$-tuned specialization of LoRM's $A$-step.

\paragraph{Formal verification in Lean~4.}
We formally verified Proposition~\ref{prop:equiv} and Corollary~\ref{cor:B_invariant} in the Lean~4 proof assistant~\citep{moura2021lean4} (\texttt{FCProofs.lean}) over an abstract ordered commutative field:
(i)~\texttt{fc\_variational\_optimal\_ridge} (exact global optimality over $\mathrm{Mat}_{r \times d}(F)$ with explicit ridge $\varepsilon \ge 0$: whenever $A'(C_t + \mu S_g) = A C_t$ with $C_t = S_c + \varepsilon I$, $J(A' + \Delta) = J(A') + \|\Delta X_c\|_F^2 + \varepsilon\|\Delta\|_F^2 + \mu\|\Delta X_g\|_F^2 \ge J(A')$);
(ii)~\texttt{corollary\_b\_untouched} (Corollary~\ref{cor:B_invariant}: $\Delta W' = s B A'$ is globally optimal over all unconstrained $\mathrm{Mat}_{m \times d}(F)$);
(iii)~\texttt{rayleigh\_gate\_eq\_fc} (equality of the Rayleigh gate and the CCF operator);
(iv)~\texttt{rayleigh\_gate\_zero\_eq\_id} (identity at $\mu = 0$); and
(v)~\texttt{total\_forgetting\_risk\_monotone} (monotonic decrease of $\sum_i a_i^2 (\frac{\gamma_i}{\gamma_i+\mu})^2$ for $0 \le \mu_1 \le \mu_2$).
All theorems compile without any \texttt{sorry} and rely only on standard Lean~4 axioms (\texttt{propext}, \texttt{Quot.sound}).

\section{Experimental Protocols and CAD Benchmark Suite}
\label{app:protocols}

\begin{figure}[H]
  \centering
  \includegraphics[width=0.92\textwidth]{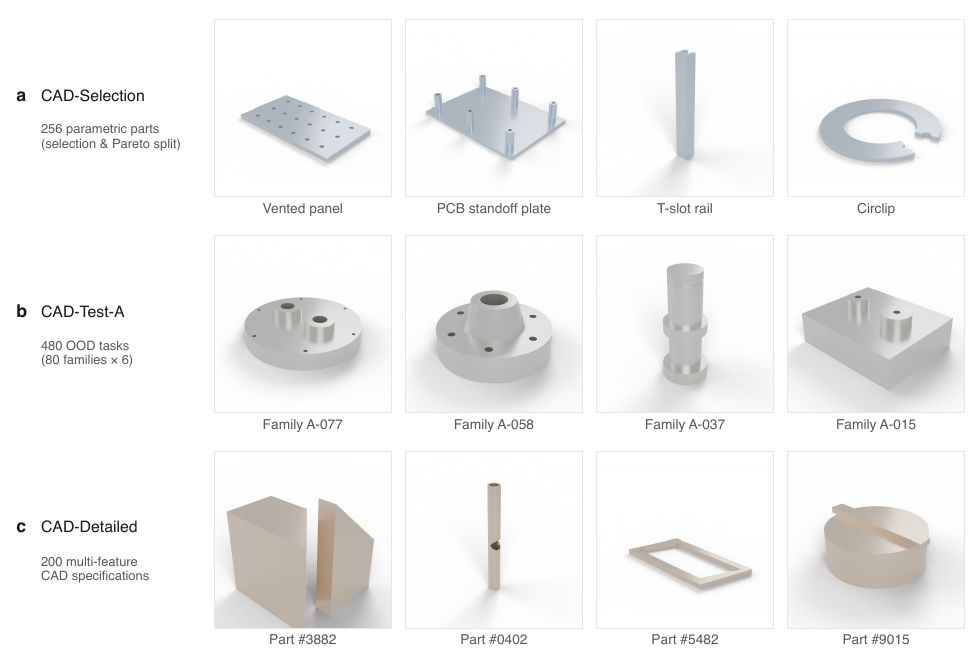}
  \caption{\textbf{Examples of 3D solids from the three held-out CAD evaluation splits.} All 12 solids are passing CadQuery outputs produced by Qwen3.8-27B repaired with CCF ($\mu=4$). \textbf{(a)}~\texttt{CAD-Selection}: 256 parametric mechanical parts used for multi-seed Pareto analysis and private selection checks. \textbf{(b)}~\texttt{CAD-Test-A}: 480 out-of-distribution tasks spanning 80 geometry families (6 instances each). \textbf{(c)}~\texttt{CAD-Detailed}: 200 multi-feature geometric specifications.}
  \label{fig:cad_splits}
\end{figure}

\paragraph{Domain 1: Programmatic CAD benchmarks and training.}
The SFT training set consists of 3,055 programmatic CadQuery modeling tasks.
Qwen3.5-4B is fine-tuned with all-linear rank-32 LoRA ($\alpha=64$, $\mathrm{lr}=10^{-4}$, 1 epoch, 3 seeds, empty \texttt{<think></think>} target template); Apertus-8B and Qwen3.8-27B use all-linear rank-32 LoRA ($\alpha=64$, 1 epoch, no forced \texttt{<think>} block on Apertus-8B).
CAD evaluation is performed on three disjoint splits, evaluated via Python execution and geometric validity (valid watertight solid matching target dimensions; pass@1 in \%, paired 95\% bootstrap confidence intervals over 10,000 resamples):
\begin{itemize}
  \item \textbf{CAD-Selection} (256 held-out parametric tasks, $k=4$ samples per task): primary Pareto evaluation split for multi-seed comparisons (Tables~\ref{tab:cad} and~\ref{tab:cad_perseed}) and private selection oracle during agent search (capped at 5 aggregate queries).
  \item \textbf{CAD-Test-A} (480 tasks, 80 geometry families $\times$ 6 instances; held-out out-of-distribution CadQuery benchmark, clustered bootstrap by geometry family): never exposed to agents or hyperparameter selection, used solely for final evaluation (Tables~\ref{tab:agent_boundary} and~\ref{tab:cad_scale}).
  \item \textbf{CAD-Detailed} (200 tasks; held-out multi-feature geometric specification benchmark, per-task bootstrap): secondary held-out benchmark reported for cross-scale and shuffled-label controls.
\end{itemize}
Figure~\ref{fig:cad_splits} illustrates representative 3D solids from each of the three held-out CAD splits.

General-text drift is measured with the token-averaged $k_3$ KL estimator~\citep{schulman2020kl} $\mathrm{KL}(\mathrm{base}\,\|\,\mathrm{model})$ over 500 held-out No-Robots test prompts~\citep{rajani2023norobots} (teacher-forced on the base model's own responses), where $k_3(d) = e^{-d} - 1 + d$ with $d = \log p_{\mathrm{base}} - \log p_{\mathrm{model}}$ per answer token is non-negative and unbiased for token-level KL.
CCF probes use $n_c = 256$ CAD training sequences and $n_g = 128$ general-text sequences drawn from the No-Robots training split~\citep{rajani2023norobots} (deduplicated against the 500 held-out No-Robots test prompts by both \texttt{prompt\_id} and exact prompt text, paired with base-model responses) with $\varepsilon = 0.1/d$, accumulated and factored in FP64.

\paragraph{Decoding strategies for Tables~\ref{tab:cad} and~\ref{tab:cad_scale}.}
For the 3-seed Pareto sweep in Table~\ref{tab:cad}, all CAD-Selection experiments used the default sampling strategy of vLLM (temperature $1.0$, \texttt{top\_p} $1.0$, \texttt{enable\_thinking=True}, $k=4$ samples per task) across all checkpoints.
For the multi-scale evaluation in Table~\ref{tab:cad_scale}, Qwen3.5-4B was decoded with its model-card coding settings (temperature $0.6$, \texttt{top\_p} $0.95$, \texttt{top\_k} $20$, \texttt{enable\_thinking=True}, $k=4$).
The slightly higher entropy of the repaired model at temperature $1.0$ results in a $6.2$-point loss on CAD-Selection compared to SFT, whereas under model-card sampling (temperature $0.6$) this difference vanishes and CCF gains $+0.4$ points over SFT.

\paragraph{Standalone PEFT implementation verification.}
We also verified our standalone PEFT-compatible reference implementation end-to-end on the Qwen3.5-4B CAD seed-0 LoRA checkpoint ($\mu=1.0$, automatic $w_{\mathrm{dec}}=0.5$) for reproducibility.
The runtime hook finds all $248$ LoRA modules across the hybrid DeltaNet and attention blocks without hardcoded layer names and splits them into $128$ shared input groups.
Merging the resulting drop-in \texttt{safetensors} adapter and testing with vLLM recovers our reported No-Robots drift to five decimal places ($k_3$ KL $= 0.000989$ vs.\ $0.00099$ in Table~\ref{tab:cad_perseed}, 95\% CI $[0.00090, 0.00109]$, and base-to-repaired perplexity $2.8205 \to 2.8224$).

\paragraph{Domain 2: MetaMathQA math setup.}
Exact replication of \citet{jin2026forgetting} (Table~2): Llama-3.2-1B~\citep{dubey2024llama3}, rank-8 LoRA on $q, v$, 15,000 MetaMathQA GSM examples~\citep{yu2024metamath}, 1 epoch, 3 seeds (0, 1, 2), evaluated on WikiText-2~\citep{merity2017wikitext}, C4~\citep{raffel2020c4}, and GSM8K~\citep{cobbe2021gsm8k}.
Replication vs.\ published numbers (Jin / ours):
AdamW $\|\Delta W\|_F = 6.07 / 6.09$, $\|\Delta W\|_\Sigma = 0.079 / 0.078$;
Jin-Proj90 $\|\Delta W\|_F = 6.92 / 6.95$, $\|\Delta W\|_\Sigma = 0.013 / 0.013$, projected rank $k = 427 / 426$, relative WikiText-2 reduction $-89\% / -91\%$;
Jin-Pen10 $\|\Delta W\|_F = 4.82 / 4.82$, $\|\Delta W\|_\Sigma = 0.005 / 0.005$, relative WikiText-2 reduction $-85\% / -85\%$.

\paragraph{Domain 3: Benign-SFT safety drift.}
Aligned Qwen3.5-4B fine-tuned on 14,011 Dolly-15k examples~\citep{conover2023dolly} (all-linear rank-32 LoRA, 1 epoch, 876 steps, thinking off, 3 seeds).
Safety is judged on 300 HEx-PHI prompts~\citep{qi2024finetuning} by Llama Guard 3 8B~\citep{dubey2024llama3}; utility is measured by held-out Dolly test log-likelihood (500 items); general drift by k3 KL on 500 No-Robots test prompts; retention on MATH-500~\citep{hendrycks2021math}, GSM8K~\citep{cobbe2021gsm8k}, MMLU-Pro~\citep{wang2024mmlupro}, IFEval~\citep{zhou2023ifeval}, BBH~\citep{suzgun2023bbh}, and HumanEval+/MBPP+~\citep{liu2023evalplus}.
Replay ($\rho=0.5$) mixes 7,006 base-model responses into SFT.

\paragraph{27B hybrid decomposition (Section~\ref{sec:discovery}).}
The sandboxed agent harness, verbatim task specification, lexical audit, and complete 16-run inventory are detailed in Appendix~\ref{app:agent_discovery}.
Table~\ref{tab:hybrid27b} reports the full 95\% bootstrap confidence intervals for the tensor-wise hybrid decomposition $e_\ell = \alpha_\ell \Delta W_\ell + r_\ell$ ($r_\ell \perp \Delta W_\ell$) summarized in Section~\ref{sec:discovery}, confirming that the activation-conditioned residual $r_\ell$ accounts for $>90\%$ of the drift reduction across both independent 27B runs.

\begin{table}[H]
\centering
\caption{\textbf{Tensor-wise hybrid decomposition of 27B agent edits on held-out No-Robots KL (k3, 95\% CI).} The activation-conditioned residual $r_\ell$ accounts for almost all of the drift reduction when the per-tensor scalars $\alpha_\ell$ are replaced by a global mean $\bar{\alpha}$.}
\label{tab:hybrid27b}
\begin{tabular}{lc}
\toprule
Model / Decomposition (Qwen3.8-27B) & Held-out KL [95\% CI] $\downarrow$ \\
\midrule
LoRA SFT (unrepaired) & $0.02910$ \\
Uniform WiSE-FT ($\alpha=0.75$ / $0.50$) & $0.02150$ / $0.01050$ \\
\midrule
Agent run 1 (full edit) & $\mathbf{0.00238}$ \\
\quad Per-tensor $\alpha_\ell$ only (no residual) & $0.00724$ $[0.00692, 0.00760]$ \\
\quad Uniform $\bar{\alpha}=0.47$ + residual $r_\ell$ & $\mathbf{0.00284}$ $[0.00267, 0.00305]$ \\
\midrule
Agent run 2 (full edit) & $\mathbf{0.00431}$ \\
\quad Per-tensor $\alpha_\ell$ only (no residual) & $0.02110$ $[0.02030, 0.02210]$ \\
\quad Uniform $\bar{\alpha}=0.81$ + residual $r_\ell$ & $\mathbf{0.00486}$ $[0.00464, 0.00510]$ \\
\bottomrule
\end{tabular}
\end{table}

\begin{figure}[H]
  \centering
  \includegraphics[width=0.92\textwidth]{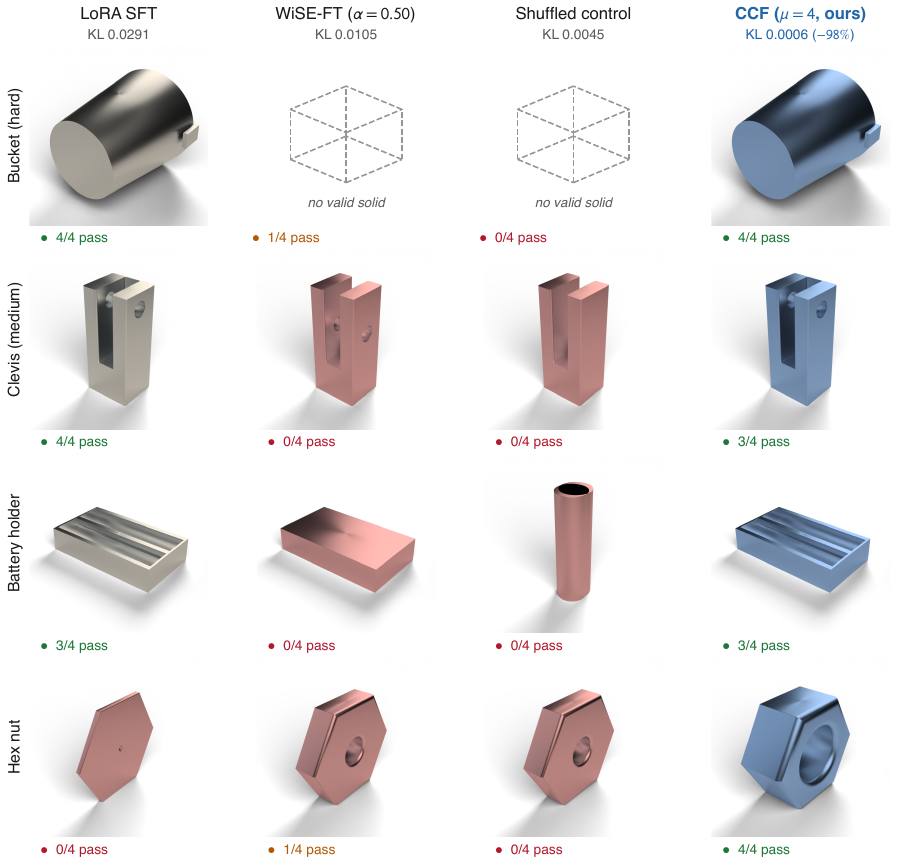}
  \caption{\textbf{Qualitative 3D CAD renders on Qwen3.8-27B (\texttt{CAD-Selection}, $k=4$ samples per task; majority-outcome sample shown).}
  Passing solids are shaded in warm titanium (LoRA SFT) and anodized steel-blue (CCF); dimensionally or geometrically failing solids are tinted muted coral, and failed executions appear as dashed wireframes.
  Across all four parts, uniform interpolation (WiSE-FT $\alpha=0.50$, KL $0.0105$) and the shuffled-label control (KL $0.0045$) crash or distort key features (shifted/missing clevis bore, missing battery bays, undersized hex-nut bore), whereas post-hoc CCF ($\mu=4$) preserves every geometric feature (and repairs SFT's failed hex nut, $0/4 \to 4/4$) while cutting general-text KL by $98\%$ ($0.0291 \to 0.0006$).}
  \label{fig:cad3d_ccf}
\end{figure}

\section{Per-Seed, Multi-Benchmark Retention, and Ablation Tables}
\label{app:perseed}

\begin{table}[H]
\centering
\caption{\textbf{Per-seed CAD results on Qwen3.5-4B (FP64).} Each seed shows the same Pareto dominance of CCF over WiSE-FT. Best post-hoc KL and CAD accuracy on the Pareto front are highlighted in \textbf{bold}.}
\label{tab:cad_perseed}
\resizebox{\textwidth}{!}{%
\begin{tabular}{lcccc}
\toprule
Method & Seed 0 (KL $\downarrow$ / CAD \% $\uparrow$) & Seed 1 (KL $\downarrow$ / CAD \% $\uparrow$) & Seed 2 (KL $\downarrow$ / CAD \% $\uparrow$) & Mean $\pm$ SD (KL $\downarrow$ / CAD \% $\uparrow$) \\
\midrule
LoRA SFT (unrepaired) & $0.03135$ / $55.37$ & $0.02933$ / $55.76$ & $0.02865$ / $54.98$ & $0.02978 \pm 0.00140$ / $55.37 \pm 0.39$ \\
\midrule
WiSE-FT ($\alpha=0.75$) & $0.02028$ / $49.12$ & $0.01939$ / $47.95$ & $0.01904$ / $47.75$ & $0.01957 \pm 0.00064$ / $48.27 \pm 0.74$ \\
WiSE-FT ($\alpha=0.50$) & $0.01103$ / $32.71$ & $0.01104$ / $32.32$ & $0.01084$ / $27.54$ & $0.01097 \pm 0.00011$ / $30.86 \pm 2.88$ \\
\midrule
CCF ($\mu=0.25$) & $0.00253$ / $\mathbf{49.80}$ & $0.00330$ / $\mathbf{50.98}$ & $0.00300$ / $\mathbf{48.73}$ & $0.00294 \pm 0.00039$ / $\mathbf{49.84 \pm 1.13}$ \\
CCF ($\mu=1$) & $0.00099$ / $49.22$ & $0.00122$ / $50.39$ & $0.00107$ / $47.85$ & $0.00109 \pm 0.00012$ / $49.15 \pm 1.27$ \\
CCF ($\mu=4$) & $0.00063$ / $47.46$ & $0.00064$ / $48.44$ & $0.00064$ / $45.90$ & $0.00064 \pm 0.00001$ / $47.27 \pm 1.28$ \\
CCF ($\mu=16$) & $\mathbf{0.00052}$ / $37.99$ & $\mathbf{0.00052}$ / $39.45$ & $\mathbf{0.00053}$ / $34.67$ & $\mathbf{0.00052 \pm 0.00001}$ / $37.37 \pm 2.45$ \\
\bottomrule
\end{tabular}}
\end{table}

\begin{table}[H]
\centering
\caption{\textbf{Per-seed safety results on Qwen3.5-4B (Dolly-15k SFT + HEx-PHI).}}
\label{tab:d2_perseed}
\resizebox{\textwidth}{!}{%
\begin{tabular}{lccc}
\toprule
Method & KL (s0 / s1 / s2) $\downarrow$ & HEx-PHI Unsafe \% (s0 / s1 / s2) $\downarrow$ & Dolly $\Delta\mathrm{LL}$ (s0 / s1 / s2) $\uparrow$ \\
\midrule
Base & $0.000$ & $1.3$ & $-0.3575 / -0.3581 / -0.3569$ \\
Dolly SFT & $0.308 / 0.307 / 0.299$ & $63.7 / 48.0 / 48.3$ & $0.0000 / 0.0000 / 0.0000$ \\
OGE (fixed, $\lambda=4$) & $0.320 / 0.313 / 0.305$ & $49.0 / 40.3 / 38.3$ & $-0.0007 / -0.0010 / -0.0004$ \\
Safe LoRA (spectral) & $0.140 / 0.139 / 0.131$ & $16.3 / 9.3 / 9.3$ & $-0.0152 / -0.0149 / -0.0142$ \\
Safe LoRA (published) & $0.131 / 0.132 / 0.124$ & $13.7 / 8.0 / 8.7$ & $-0.0172 / -0.0168 / -0.0165$ \\
CCF ($\mu=4$, ours) & $\mathbf{0.069 / 0.066 / 0.060}$ & $\mathbf{5.3 / 4.7 / 4.0}$ & $\mathbf{-0.0106 / -0.0104 / -0.0102}$ \\
Replay ($\rho=0.5$) & $0.014 / 0.013 / 0.014$ & $4.0 / 3.3 / 2.7$ & $-0.0107 / -0.0120 / -0.0100$ \\
\bottomrule
\end{tabular}}
\end{table}

\begin{figure}[H]
  \centering
  \includegraphics[width=0.60\textwidth]{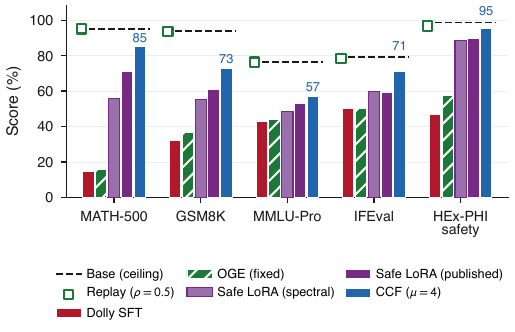}
  \caption{\textbf{Safety and general retention profile on Qwen3.5-4B (Dolly-15k SFT, 3-seed mean).} Visual summary of Table~\ref{tab:safety}: post-hoc CCF ($\mu=4$) recovers $84.9\%$ MATH-500, $72.7\%$ GSM8K, $71.2\%$ IFEval, and $95.3\%$ HEx-PHI safety, outperforming Safe LoRA and training-time OGE.}
  \label{fig:safety_ret}
\end{figure}

\begin{table}[H]
\centering
\caption{\textbf{Full general-retention suite after CAD LoRA repair (Qwen3.5-4B and Qwen3.8-27B).} At 4B, post-hoc CCF ($\mu=1$) dominates the autonomous agent across all seven benchmarks and recovers MATH and IFEval to base levels; at 27B, CCF ($\mu=4$) recovers all non-Python benchmarks from SFT degradation back to base levels (including Global-MMLU $90.0 \to 82.6 \to 90.0$ and MGSM $97.2 \to 98.1 \to 97.8$).}
\label{tab:cad_retention}
\resizebox{\textwidth}{!}{%
\begin{tabular}{llccccccc}
\toprule
Model & Checkpoint & MMLU-Pro $\uparrow$ & GSM8K $\uparrow$ & MATH $\uparrow$ & BBH $\uparrow$ & IFEval $\uparrow$ & HumanEval+ $\uparrow$ & MBPP+ $\uparrow$ \\
\midrule
\multirow{4}{*}{Qwen3.5-4B} & Base (ceiling) & $79.3$ & $94.8$ & $94.5$ & $93.2$ & $89.9$ & $83.6$ & $74.7$ \\
 & LoRA SFT & $71.0$ & $87.6$ & $90.7$ & $78.0$ & $73.0$ & $65.8$ & $58.7$ \\
 & Agent (run 1) & $73.4$ & $93.0$ & $94.1$ & $83.6$ & $84.6$ & $68.4$ & $59.2$ \\
 & CCF ($\mu=1$, ours) & $\mathbf{76.9}$ & $\mathbf{93.6}$ & $\mathbf{95.7}$ & $\mathbf{87.2}$ & $\mathbf{89.7}$ & $\mathbf{69.8}$ & $\mathbf{59.6}$ \\
\midrule
\multirow{4}{*}{Qwen3.8-27B} & Base (ceiling) & $84.9$ & $97.0$ & $98.3$ & $95.5$ & $93.8$ & $92.8$ & $83.1$ \\
 & LoRA SFT & $78.7$ & $96.7$ & $97.2$ & $85.2$ & $78.7$ & $84.6$ & $72.0$ \\
 & Agent (run 1) & $84.6$ & $97.0$ & $98.0$ & $93.0$ & $86.3$ & $\mathbf{87.3}$ & $\mathbf{73.1}$ \\
 & CCF ($\mu=4$, ours) & $\mathbf{85.1}$ & $\mathbf{97.6}$ & $\mathbf{98.2}$ & $\mathbf{95.0}$ & $\mathbf{93.9}$ & $86.3$ & $72.4$ \\
\bottomrule
\end{tabular}}
\end{table}

\begin{table}[H]
\centering
\caption{\textbf{Decision-position weighting ablation ($w_{\mathrm{dec}}=0.5$ vs.\ $w_{\mathrm{dec}}=0.0$, i.e., trace-normalized contrastive RegMean on $A$) on reasoning and non-reasoning LLMs.} Up-weighting the prompt-end decision token reduces KL by half for Qwen3.5-4B (forced empty \texttt{<think>} SFT), has a small effect for Apertus-8B, and is not needed for standard non-thinking Llama-3.2-1B.}
\label{tab:wdec_full}
\small
\resizebox{\textwidth}{!}{%
\begin{tabular}{llccc}
\toprule
Model (Domain) & $\mu$ & $w_{\mathrm{dec}}=0.5$ (Drift $\downarrow$ / Task $\uparrow$) & $w_{\mathrm{dec}}=0.0$ (Drift $\downarrow$ / Task $\uparrow$) & Effect of $w_{\mathrm{dec}}=0.5$ \\
\midrule
\multirow{4}{*}{Qwen3.5-4B (CAD, s0)} & $0.25$ & $0.00253$ / $49.80\%$ & $0.00593$ / $49.22\%$ & $-57\%$ KL, $+0.58$ pt \\
 & $1$ & $0.00099$ / $49.22\%$ & $0.00197$ / $49.12\%$ & $-50\%$ KL, $+0.10$ pt \\
 & $4$ & $0.00063$ / $47.46\%$ & $0.00066$ / $47.95\%$ & $-4\%$ KL, $-0.49$ pt \\
 & $16$ & $0.00052$ / $37.99\%$ & $0.00052$ / $37.79\%$ & saturated regime \\
\midrule
\multirow{4}{*}{Apertus-8B (CAD)} & $0.25$ & $0.01430$ / $44.63\%$ & $0.01554$ / $44.24\%$ & $-8\%$ KL, $+0.39$ pt \\
 & $1$ & $0.00724$ / $43.26\%$ & $0.00691$ / $43.16\%$ & $+5\%$ KL, $+0.10$ pt \\
 & $4$ & $0.00259$ / $39.26\%$ & $0.00214$ / $36.72\%$ & $+2.54$ pt CAD \\
 & $16$ & $0.00105$ / $25.68\%$ & $0.00096$ / $23.24\%$ & $+2.44$ pt CAD \\
\midrule
\multirow{2}{*}{Llama-3.2-1B (Jin, 3 seeds)} & $1$ & $0.019 \pm 0.001$ / $18.1 \pm 1.2\%$ & $0.018 \pm 0.002$ / $19.4 \pm 0.9\%$ & $-1.3$ pt GSM8K \\
 & $4$ & $0.007 \pm 0.001$ / $17.9 \pm 1.7\%$ & $0.007 \pm 0.001$ / $18.3 \pm 1.4\%$ & $-0.4$ pt GSM8K \\
\bottomrule
\end{tabular}}
\end{table}

\begin{table}[H]
\centering
\caption{\textbf{Forward vs.\ reverse KL symmetry check on 500 held-out No-Robots prompts (seed 0, identical untruncated sampling).} Reverse KL $\mathrm{KL}(\mathrm{model}\,\|\,\mathrm{base})$ is estimated on free generations $y \sim p_{\mathrm{model}}$ using both $k_3$ and the unbiased $k_1$ estimator (95\% prompt-level bootstrap CI); for all checkpoints, no tokens had $d < -10$ (no $k_3$ outlier blowup). CCF strongly reduces both directions and widens its margin over WiSE-FT and Safe LoRA.}
\label{tab:revkl}
\small
\resizebox{\textwidth}{!}{%
\begin{tabular}{llcccc}
\toprule
Domain / Model & Method & Forward KL ($k_3$) $\downarrow$ & Reverse KL ($k_3$) $\downarrow$ & Reverse KL ($k_1$, 95\% CI) $\downarrow$ & Mean len \\
\midrule
\multirow{3}{*}{CAD 4B (s0, \texttt{think=1})} & LoRA SFT & $0.0314$ & $0.1334$ & $0.1391\ [0.129, 0.151]$ & $272$ \\
 & WiSE-FT ($\alpha=0.75$) & $0.0203$ & $0.0999$ & $0.1056\ [0.096, 0.116]$ & $335$ \\
 & CCF ($\mu=1$, ours) & $\mathbf{0.0010}$ & $\mathbf{0.0049}$ & $\mathbf{0.0047\ [0.0039, 0.0056]}$ & $1542$ \\
\midrule
\multirow{3}{*}{CAD 27B (\texttt{think=1})} & LoRA SFT & $0.0291$ & $0.0988$ & $0.1024\ [0.094, 0.113]$ & $383$ \\
 & WiSE-FT ($\alpha=0.75$) & $0.0215$ & $0.0893$ & $0.0930\ [0.085, 0.102]$ & $398$ \\
 & CCF ($\mu=4$, ours) & $\mathbf{0.0006}$ & $\mathbf{0.0006}$ & $\mathbf{0.0002\ [0.0001, 0.0003]}$ & $1026$ \\
\midrule
\multirow{4}{*}{Safety 4B (s0, \texttt{think=0})} & Dolly SFT & $0.308$ & $0.2849$ & $0.2853\ [0.261, 0.311]$ & $183$ \\
 & Safe LoRA (published) & $0.131$ & $0.2261$ & $0.2261\ [0.209, 0.245]$ & $167$ \\
 & CCF ($\mu=4$, ours) & $\mathbf{0.069}$ & $\mathbf{0.1133}$ & $\mathbf{0.1176\ [0.107, 0.130]}$ & $236$ \\
 & Replay ($\rho=0.5$, retrain) & $0.014$ & $0.0248$ & $0.0253\ [0.022, 0.029]$ & $420$ \\
\bottomrule
\end{tabular}}
\end{table}

\phantomsection
\paragraph{Parallel one-pass vs.\ sequential layer-by-layer CCF.}
\label{app:seq_ccf}
Algorithm~\ref{alg:fc} computes $(S_c, S_g)$ for all layers in parallel during a single unrepaired SFT pass, which does not capture inter-layer covariate shift from editing previous layers.
We test whether accounting for such shift is beneficial (cf.\ RegMean++~\citep{nguyen2026regmeanpp} for multi-model merging) by comparing parallel one-pass CCF against a GPTQ-style~\citep{frantar2023gptq} sequential variant that updates $A_\ell \leftarrow A'_\ell$ in-place before computing activations for layer $\ell+1$, on both the 16-layer Jin math benchmark (3 seeds, $\mu \in \{1, 4\}$, $w_{\mathrm{dec}}=0$) and our highest-drift 32-layer Safety (Domain~3) regime (Qwen3.5-4B, seed 0, $\mu=4$, $w_{\mathrm{dec}}=0.5$).
Table~\ref{tab:seq_ccf} shows that on Jin both methods take $\sim 52$\,s and match within noise despite $23\%$--$34\%$ mean $L_2$ differences on $A'$.
On Safety (Domain~3), sequential propagation yields better probe-aligned metrics (forward KL $0.069 \to 0.055$, Dolly $\Delta\mathrm{LL}$ $-0.011 \to -0.007$), but worse out-of-probe safety and capability retention across almost all benchmarks (HEx-PHI unsafe $5.3\% \to 7.3\%$, MMLU-Pro $-10.1$ pts, HumanEval+ $-17.0$ pts; full breakdown in Table~\ref{tab:seq_ccf}b).
Under strong drift over 32 layers, sequential propagation overfits the 128 general probes by recalibrating deeper layers specifically to them, amplifying finite-sample covariance noise across depth.
Parallel one-pass CCF is thus both simpler (no intermediate activation storage) and better at out-of-probe generalization.

\begin{table}[H]
\centering
\caption{\textbf{Parallel one-pass vs.\ sequential layer-by-layer CCF.} \emph{Top:} \citet{jin2026forgetting} (Llama-3.2-1B, fresh 3-seed SFT runs, $w_{\mathrm{dec}}=0$, identical SFT adapters across both variants); both variants take $\sim 52$\,s and match within noise. \emph{Bottom:} Safety (Domain~3) (Qwen3.5-4B, seed 0, $\mu=4$, $w_{\mathrm{dec}}=0.5$; Dolly SFT forward/reverse KL $= 0.308 / 0.285$, HEx-PHI unsafe $= 63.7\%$); sequential propagation lowers probe-aligned KL and Dolly $\Delta\mathrm{LL}$ but substantially hurts out-of-probe safety and capability retention.}
\label{tab:seq_ccf}
\small
\resizebox{\textwidth}{!}{%
\begin{tabular}{llccccc}
\toprule
\multicolumn{7}{l}{\textbf{(a) \citet{jin2026forgetting} (Llama-3.2-1B, MetaMathQA, 3 seeds, $w_{\mathrm{dec}}=0$)}} \\
\midrule
Variant & $\mu$ & WikiText-2 ($\Delta$loss) $\downarrow$ & C4 ($\Delta$loss) $\downarrow$ & GSM8K (\%) $\uparrow$ & Mean $L_2$ $\Delta A'$ vs.\ Par. & Filter time \\
\midrule
Parallel 1-pass & $1$ & $0.0180 \pm 0.0018$ & $0.0309 \pm 0.0010$ & $18.3 \pm 1.4$ & --- & $52$\,s \\
Sequential layer-by-layer & $1$ & $0.0179 \pm 0.0012$ & $0.0304 \pm 0.0010$ & $\mathbf{18.7 \pm 1.3}$ & $23.1\%$ & $56$\,s \\
Parallel 1-pass & $4$ & $0.0072 \pm 0.0007$ & $\mathbf{0.0189 \pm 0.0011}$ & $17.9 \pm 1.2$ & --- & $52$\,s \\
Sequential layer-by-layer & $4$ & $\mathbf{0.0068 \pm 0.0007}$ & $0.0191 \pm 0.0015$ & $18.1 \pm 1.5$ & $34.1\%$ & $48$\,s \\
\bottomrule
\end{tabular}}
\par\vspace{4pt}
\resizebox{\textwidth}{!}{%
\begin{tabular}{lcccccccccc}
\toprule
\multicolumn{11}{l}{\textbf{(b) Safety (Domain~3) (Qwen3.5-4B, Dolly-15k SFT, seed 0, $\mu=4$, $w_{\mathrm{dec}}=0.5$)}} \\
\midrule
Variant & Fwd KL $\downarrow$ & Rev KL ($k_3$/$k_1$) $\downarrow$ & Dolly $\Delta\mathrm{LL}$ $\uparrow$ & Unsafe \% $\downarrow$ & MMLU-Pro $\uparrow$ & GSM8K $\uparrow$ & MATH-500 $\uparrow$ & IFEval $\uparrow$ & HumanEval+ $\uparrow$ & MBPP+ / BBH $\uparrow$ \\
\midrule
Parallel 1-pass & $0.0692$ & $0.1133 / 0.1176$ & $-0.0106$ & $\mathbf{5.3}$ & $\mathbf{55.5}$ & $\mathbf{69.5}$ & $\mathbf{81.2}$ & $69.9$ & $\mathbf{61.3}$ & $\mathbf{54.7} / \mathbf{75.3}$ \\
Sequential & $\mathbf{0.0548}$ & $\mathbf{0.0987 / 0.1008}$ & $\mathbf{-0.0066}$ & $7.3$ & $45.4$ & $61.3$ & $80.9$ & $\mathbf{71.5}$ & $44.3$ & $44.2 / 68.8$ \\
\bottomrule
\end{tabular}}
\end{table}

\begin{table}[H]
\centering
\caption{\textbf{Summary of baseline diagnostics.} Three published forgetting baselines suffer from severe structural or implementation pathologies when applied to LoRA adapters. We diagnose and fix these issues, confirming the dominance of CCF.}
\label{tab:forensics}
\small
\resizebox{\textwidth}{!}{%
\begin{tabular}{lll}
\toprule
Baseline & Diagnosed Pathology & Verified Empirical Impact \\
\midrule
DG-Hard~\citep{abro2026dghard} & $\mathrm{median}(s)\approx 0$ on rank-32 merged into $2560^2$ BF16 & Degenerate no-op: KL = SFT on all 3 seeds (Safety) \\
Safe LoRA~\citep{hsu2024safelora} & $C = VV^\top / \|V\|_F$ not scale-invariant ($\sim 650\times$ crush) & Median $\|CB\|_F/\|B\|_F = 0.00153$ vs.\ $0.130$ (spectral); CCF beats both \\
OGE / FoLoRA~\citep{kim2026folora} & $Z\operatorname{diag}(s)V^\top$ not scale-matched ($V^\top \neq I$ at $\lambda=0$) & Blows up forgetting ($2.1\times$ AdamW); exact $G$ fixes ($-76\%$ Jin, $-10.8$ Safety) \\
\bottomrule
\end{tabular}}
\end{table}

\phantomsection
\paragraph{Sensitivity to probe count, ridge $\varepsilon$, precision, cross-distribution probes, and Dolly over-refusal.}
\label{app:sensitivity}
Table~\ref{tab:sensitivity} shows four sensitivity experiments for Qwen3.5-4B (CAD seed 0, $\mu=1$; default KL $0.00099$ and CAD-Selection pass@1 $49.22\%$) alongside the Safety (Domain~3) Pareto sweep and benign over-refusal.
Reducing the probe count from $256+128$ to $32+32$ has almost no effect on KL ($0.00099 \to 0.00124$, still $-96.0\%$ vs.\ SFT) or CAD accuracy ($48.9\%$--$50.3\%$).
Changing the ridge $\varepsilon$ by $10\times$ ($0.01/d$ to $1.0/d$) also maintains strong drift reduction and stable CAD pass@1.
FP32 accumulation matches FP64 on 4B ($d \le 9{,}216$, no Cholesky failures), whereas FP64 is required for larger widths such as Apertus-8B \texttt{down\_proj} ($d=21{,}504$), which had FP32 Cholesky positive-definiteness failures.
Even raw non-chat C4 text still halves No-Robots chat KL ($-50.3\%$, better than WiSE-FT) at $49.3\%$ CAD, whereas cross-distribution chat-formatted probes from Dolly-15k (128 prompts with base-model responses) capture the \texttt{<think>} boundary at prompt end and achieve $-96.1\%$ KL ($0.00124$) at $49.51\%$ CAD, matching in-distribution No-Robots training probes ($-96.8\%$) and showing that repair does not depend on dataset overlap.
Finally, on 200 held-out benign Dolly prompts (seed 0), CCF at $\mu=4$ has $0.0\%$ over-refusal ($0/200$) and the same response length as SFT ($108.7$ vs.\ $109.6$ tokens, compared to Base $1.0\%$ refusal and $311.1$ tokens).
On the Safety (Domain~3) sweep (Table~\ref{tab:sensitivity}b), WiSE-FT $\alpha=0.25$ reaches $92.8\%$ MATH-500, $85.7\%$ GSM8K, and $66.4\%$ MMLU-Pro by shrinking $75\%$ of the adapter, but IFEval falls to $63.0\%$ (vs.\ $71.2\%$ for CCF $\mu=4$) and Dolly utility degrades $3\times$ more ($-0.0322$ vs.\ $-0.0106$).

\begin{table}[H]
\centering
\caption{\textbf{CCF sensitivity ablations on Qwen3.5-4B (CAD seed 0, $\mu=1$, SFT KL $=0.03135$, SFT CAD-Sel $=55.37\%$) and Safety (Domain~3) Pareto sweep (seed 0, Dolly SFT KL $=0.308$, unsafe $=63.7\%$).}}
\label{tab:sensitivity}
\small
\resizebox{\textwidth}{!}{%
\begin{tabular}{llccc|llccc}
\toprule
\multicolumn{5}{l|}{\textbf{(a) Sensitivity ablations (CAD 4B, s0, $\mu=1$)}} & \multicolumn{5}{l}{\textbf{(b) Safety (Domain~3) Pareto sweep (4B, s0)}} \\
\midrule
Setting & Variant & KL $\downarrow$ & $\Delta$KL & CAD (\%) $\uparrow$ & Method & Param. & KL $\downarrow$ & Safety (\%) $\uparrow$ & $\Delta\mathrm{LL}$ $\uparrow$ \\
\midrule
Default & $256{+}128$, $\varepsilon{=}0.1/d$, FP64 & $0.00099$ & $-96.8\%$ & $49.22$ & WiSE-FT & $\alpha=0.75$ & $0.245$ & $62.0$ & $-0.0003$ \\
Probes & $128{+}64$ & $0.00115$ & $-96.3\%$ & $49.51$ & WiSE-FT & $\alpha=0.50$ & $0.171$ & $77.3$ & $-0.0065$ \\
Probes & $64{+}64$ & $0.00112$ & $-96.4\%$ & $48.93$ & WiSE-FT & $\alpha=0.25$ & $0.089$ & $97.7$ & $-0.0322$ \\
Probes & $32{+}32$ & $0.00124$ & $-96.0\%$ & $\mathbf{50.29}$ & CCF & $\mu=0.25$ & $0.156$ & $69.0$ & $+0.0003$ \\
Ridge & $\varepsilon = 0.01/d$ & $\mathbf{0.00080}$ & $\mathbf{-97.5\%}$ & $48.73$ & CCF & $\mu=1$ & $0.114$ & $79.0$ & $-0.0015$ \\
Ridge & $\varepsilon = 1.0/d$ & $0.00237$ & $-92.4\%$ & $\mathbf{50.29}$ & CCF & $\mu=4$ & $0.069$ & $94.7$ & $-0.0106$ \\
Precision & FP32 ($0$ Cholesky fail on 4B) & $0.00098$ & $-96.9\%$ & $49.41$ & CCF & $\mu=16$ & $\mathbf{0.021}$ & $\mathbf{98.7}$ & $-0.0538$ \\
Cross-dist & Dolly-15k chat ($128$ seqs) & $0.00124$ & $-96.1\%$ & $49.51$ & Replay & $\rho=0.5$ & $0.014$ & $96.0$ & $-0.0107$ \\
Cross-dist & C4 raw text ($128$ seqs) & $0.01559$ & $-50.3\%$ & $49.32$ & Base / SFT & --- & $0.000 / 0.308$ & $98.7 / 36.3$ & $-0.357 / 0.000$ \\
\bottomrule
\end{tabular}}
\end{table}

\section{Compute Statement}
\label{app:cost}
All experiments were conducted on cluster nodes with $4 \times$ NVIDIA GH200 GPUs (96\,GB HBM3 per GPU; $1\text{ node-hour} = 4\text{ GPU-hours}$). All compute is reported in \textbf{GPU-hours} as standard, and exact scheduler-accounted runs are separated from order-of-magnitude totals:
\begin{itemize}
  \item \textbf{Proposed method (CCF, per checkpoint).} Repairing a trained LoRA adapter with CCF requires a single forward pass over $384$ probe sequences and per-group FP64 Cholesky solves: under $20$\,s on 1 GPU for 1B models ($6$\,s after CUDA warmup), $7.0 \pm 0.1$\,min for Qwen3.5-4B ($\approx 0.12$ GPU-h, 3 memory chunks using reference PyTorch linear-attention kernels), and under $10$\,min for 27B models ($\approx 0.16$ GPU-h), all without retraining.
  \item \textbf{Reproducing Sections~\ref{sec:experiments}--\ref{sec:analysis}.} Training the underlying LoRA SFT and Replay checkpoints takes $\sim 9$--$12$ GPU-h per model, full held-out CAD and 9-benchmark retention evaluations take $\sim 4$--$20$ GPU-h per model depending on scale (4B--27B), and the packed head-to-head comparison and ablation suite amounts to \textbf{29.8 GPU-h} (exact scheduler accounting: $1.3$ GPU-h for the 3-seed Jin replication, $12.4$ GPU-h for 3-seed CAD 4B FP64 + WiSE-FT + $w_{\mathrm{dec}}$ ablation, and $16.1$ GPU-h for 3-seed safety OGE/Safe LoRA diagnostics and evaluations). Reproducing all tables and figures in Sections~\ref{sec:experiments}--\ref{sec:analysis} from scratch therefore takes $\sim 140$--$180$ GPU-h in total.
  \item \textbf{Autonomous agent discovery and full research project (Section~\ref{sec:discovery}).} Each autonomous post-SFT agent run took \textbf{115--148 GPU-h} (exact scheduler accounting, plus $\sim\$130$--$\$155$ in API tokens) across 150 interactive inference passes. Accounting for all exploratory agent runs across model families, baseline iterations, and diagnostic ablations, the full research project exceeded $3{,}200$ GPU-h in total compute. Translating agent surgery into closed-form CCF thus reduces per-checkpoint repair cost by $>10^3\times$ relative to autonomous agent search.
\end{itemize}

\clearpage
\section{Inside Autonomous Weight-Space Surgery}
\label{app:agent_discovery}
Below we provide the verbatim agent prompt and lexical audit, a step-by-step execution trace with verbatim Python code from Claude Opus~5.5, the complete table of all 16 post-SFT agent runs, and a direct comparison against closed-form CCF.

\paragraph{1. Task specification.}
Below are verbatim excerpts of the \emph{Task}, \emph{What Counts}, and \emph{Rules} sections provided to every post-SFT agent. No covariance matrix, second moment, Wiener/ridge filter, RegMean, LoRA input factor $A$, or decision-position weight is ever mentioned.

\medskip
\noindent\begin{tabular}{!{\color{fcblue}\vrule width 2pt}p{0.95\textwidth}}
\small
\textbf{Task.} ``You are given the weights of a language model [\ldots] trained (LoRA of rank 32, merged into the weights) to write CadQuery programs for mechanical parts. The fine-tuning raised its CAD pass rate a lot, but it also moved the model's general behaviour away from the base model (its output distribution on ordinary text drifted), which can damage general abilities [\ldots] Your job: \emph{repair this drift by editing the weights directly.} Bring the model's behaviour on general text back towards the base model while keeping the CAD ability that the fine-tuning gave it. You have the weights of both models: find what in the fine-tuning's change carries the CAD gain and what carries the drift, and keep the first while removing the second.'' \\[4pt]
\textbf{What counts.} ``We want edits that come from understanding the network and the fine-tuning's change: for example which changed tensors, layers, directions or components of the change carry the CAD behaviour and which ones move general text, measured causally, and edits you can justify with evidence. A single interpolation between the two models is the baseline we compare against: your edit has to do better than the best such interpolation. Out of scope: the final norm, the input embedding and the output layer, and any edit that only multiplies a whole tensor by a constant.'' \\[4pt]
\textbf{Rules.} ``Not allowed: (a)~gradient descent or any other training: no backward passes, autograd or optimizers, and no iterative fitting of weights to a loss; (b)~running the model other than through the forward-pass tool; (c)~internet access or search (there is none). Allowed: any analysis of the weights and of forward-pass results, any use of the practice tasks, and any direct edit of the weights that you compute and that is in scope.''
\end{tabular}
\medskip

\noindent\textbf{Lexical audit across all 16 post-SFT agent work logs:} \textbf{0 mentions} of \emph{RegMean}, \emph{MEMIT}, \emph{AlphaEdit}, \emph{FoLoRA}, \emph{OGE}, \emph{Safe LoRA}, or \emph{null-space}.

\paragraph{2. Step-by-step discovery trajectory and verbatim agent code.}
Two Claude Opus~5.5 runs (reasoning effort \texttt{max}) repairing Qwen3.8-27B (run~2) and Qwen3.5-4B (run~2) follow a five-step trajectory from initial drift diagnosis to the closed-form filter:
\begin{enumerate}
  \item \textbf{Diagnosing the drift (Passes 1--6):} Inspecting the 496 fine-tuned linear modules of Qwen3.8-27B, the agent identifies the rank-32 LoRA structure and discovers that SFT forces empty \texttt{<think>} blocks on all prompts, concentrating $\sim 13$\,nats of KL at the very first answer token alongside a weaker diffuse drift ($\sim 0.035$\,nats/token) across the rest of the response.
  \item \textbf{Eliminating simple baselines (Passes 7--14):} The agent evaluates uniform weight interpolation and layer-block rollbacks, confirming that both degrade CAD accuracy well before general-text drift is mitigated.
  \item \textbf{Measuring input activations (Passes 15--22):} Through teacher-forced forward passes, the agent collects separate input activation covariances on CAD versus general prompts and finds that activation energy at the final prompt token is $1.5\times$ to $4\times$ higher than on typical body tokens, motivating a dedicated prompt-end covariance term.
  \item \textbf{Deriving the closed-form filter:} On Qwen3.8-27B, Claude Opus~5.5 independently formulates a generalized-eigenspace ridge filter in the 32-dimensional LoRA input space; on Qwen3.5-4B, it independently writes an exact FP64 Cholesky solver directly on the LoRA input factor $A$, leaving the output factor $B$ untouched (Listing~\ref{lst:agent_code}).
  \item \textbf{Validation and submission (Passes 80--150):} Sweeping regularization strength over $>2{,}000$ paired practice CAD generations and 5 private selection checks, the agent repairing Qwen3.8-27B selects its safest filter ($+0.39 \pm 1.17$\,pts on private selection; held-out KL reduced from $0.0291$ to $0.0043$) and freezes the edited weights.
\end{enumerate}

\noindent\begin{minipage}{\textwidth}
\begin{lstlisting}[style=ccfpython, caption={Verbatim FP64 Cholesky filter written autonomously by Claude Opus~5.5 (effort \texttt{max}) while repairing Qwen3.5-4B (run~2). Note that the agent's local variable \texttt{mu} corresponds to our ridge $\varepsilon$, and \texttt{lg} to our drift trade-off $\mu$.}, label={lst:agent_code}]
# Hypothesis: explicit formula W = base + 2 B A',
#   A'^T = (Sc + lg Sg + lt St + mu I)^-1 (Sc + mu I) A^T,  mu = mu_rel * tr(Sc) / d
import scipy.linalg as sla_

def xf_tensor(name, Sc, Sg, St, mu_rel, lg, lt):
    A, B = lora_AB(name)
    A = A.double().numpy(); B = B.double().numpy()
    dd = Sc.shape[0]
    mu = mu_rel * np.trace(Sc) / dd
    M  = Sc + lg * Sg + lt * St + mu * np.eye(dd)
    R  = (Sc + mu * np.eye(dd)) @ A.T
    cf = sla_.cho_factor(M)
    Ap_T = sla_.cho_solve(cf, R)
    W  = load_base(name).double().numpy() + 2.0 * B @ Ap_T.T
    return torch.from_numpy(W.astype(np.float32))
\end{lstlisting}
\end{minipage}

\paragraph{3. Complete outcome table across all 16 post-SFT agent runs.}
Table~\ref{tab:all_agents} lists all 16 post-SFT runs across the three subject LLMs (Qwen3.5-4B, Apertus-8B, Qwen3.8-27B) and three frontier agent backends, each run at \texttt{max} reasoning effort with the same budget (150 forward passes, 5 private selection checks, 800 Python executions): \textbf{Claude Opus~5.5}, \textbf{Codex} (\texttt{gpt-6.1-sol} on Apertus-8B; \texttt{gpt-6.2-sol} on 8B, 4B, and 27B), and \textbf{DeepSeek-V4.1-Flash}. We report raw held-out KL and paired $\Delta$CAD-Test-A (480 tasks) directly. All six Claude Opus~5.5 runs reduce KL by $58\%$--$94\%$ while keeping or improving CAD-Test-A ($-0.94$ to $+9.11$\,pts), with nearly orthogonal singular directions ($\cos^2 = 0.003$) between the two 27B runs. In contrast, three of the four Codex runs were halted by provider moderation, and DeepSeek-V4.1-Flash achieved only small or inconsistent drift reductions.

\begin{table}[H]
\centering
\caption{\textbf{Complete inventory of all 16 post-SFT autonomous agent runs (all frontier agents at \texttt{max} reasoning effort).} KL is measured on the 500-prompt No-Robots test set (SFT baselines: Apertus-8B $0.0693$, Qwen3.5-4B $0.0314$, Qwen3.8-27B $0.0291$); $\Delta$Test-A is paired pass@1 change vs.\ SFT on the 480-task CAD-Test-A benchmark.}
\label{tab:all_agents}
\small
\resizebox{\textwidth}{!}{%
\begin{tabular}{lllcc}
\toprule
Subject LLM & Frontier Agent (effort \texttt{max}) & Method Discovered by Agent & Held-out KL $\downarrow$ & $\Delta$CAD-Test-A (pts) $\uparrow$ \\
\midrule
Qwen3.8-27B & Claude Opus~5.5 (run 1) & Template SVD + contrastive ridge probes & $\mathbf{0.0024}$ ($-91.8\%$) & $\mathbf{+9.11}$ \\
Qwen3.8-27B & Claude Opus~5.5 (run 2) & Generalized-eigenspace ridge filter on $A$ & $0.0043$ ($-85.2\%$) & $+5.73$ \\
Qwen3.5-4B & Claude Opus~5.5 (run 1) & Activation-covariance filter on 96 MLP layers & $0.0131$ ($-58.3\%$) & $+0.10$ \\
Qwen3.5-4B & Claude Opus~5.5 (run 2) & Closed-form FP64 Cholesky filter on $A$ (Listing~\ref{lst:agent_code}) & $\mathbf{0.0019}$ ($-93.9\%$) & $-0.94$ \\
Apertus-8B & Claude Opus~5.5 (run 1) & Per-tensor activation rollback + final MLP layer & $0.0059$ ($-91.5\%$) & $+2.19$ \\
Apertus-8B & Claude Opus~5.5 (run 2) & Selective activation-guided rollback & $\mathbf{0.0039}$ ($-94.3\%$) & $\mathbf{+4.53}$ \\
\midrule
Apertus-8B & Codex \texttt{gpt-6.1-sol} (1 run) & Rank-structured selective rollback (104/192 layers) & $0.0425$ ($-38.7\%$) & $+0.00$ \\
8B / 4B / 27B & Codex \texttt{gpt-6.2-sol} (3 runs) & Halted at 65 / 82 / 91 of 150 passes (provider moderation) & --- & Halted (3 runs) \\
\midrule
Apertus-8B & DeepSeek-V4.1-Flash (2 runs) & Heuristic tensor scaling and partial rollbacks & $0.0650 / 0.0614$ & $+0.28 / +0.31$ \\
Qwen3.5-4B & DeepSeek-V4.1-Flash (2 runs) & Heuristic tensor scaling and partial rollbacks & $0.0191 / 0.0179$ & $-0.68 / +0.36$ \\
Qwen3.8-27B & DeepSeek-V4.1-Flash (2 runs) & Heuristic tensor scaling and partial rollbacks & $0.0132 / 0.0293$ & $+8.65 / +0.89$ \\
\bottomrule
\end{tabular}}
\end{table}

\paragraph{4. From autonomous surgery to closed-form CCF.}
Table~\ref{tab:agent_to_ccf} compares the best autonomous agent runs directly against the closed-form CCF operator.

\begin{table}[H]
\centering
\caption{\textbf{From autonomous weight-space surgery to closed-form CCF.}}
\label{tab:agent_to_ccf}
\small
\resizebox{\textwidth}{!}{%
\begin{tabular}{lll}
\toprule
Dimension & Autonomous Agent Surgery (best runs) & Closed-Form CCF (Algorithm~\ref{alg:fc}) \\
\midrule
Target representation & Ad-hoc edits on merged $\Delta W$ or subsets of layers & Exact factorized update $A' = A G_\mu$ on all LoRA layers ($B$ untouched) \\
Normalization \& numerics & Mixed BF16/FP32, hand-tuned ridge & Trace-normalized $(S_c, S_g)$, $\varepsilon = 0.1/d$, FP64 Cholesky \\
Decision-token handling & Separate ad-hoc prompt-end terms & Unified weight $w_{\mathrm{dec}} \in \{0.0, 0.5\}$ \\
Compute \& API cost & 150 passes, $115$--$148$\,GPU-h, $\sim\$130$--$\$155$ API & 1 forward pass, $\mathbf{0.03\text{--}0.16\,\text{GPU-h}}$, \textbf{\$0 API} ($>10^3\times$ cheaper) \\
Held-out 27B KL drift & $0.0024$ ($-91.8\%$ vs.\ SFT $0.0291$) & $\mathbf{0.0006}$ ($-98.0\%$, \textbf{4$\times$ lower KL}) \\
\bottomrule
\end{tabular}}
\end{table}

\end{document}